# A Benchmarking and Evaluation Framework for Measuring the Performance of Large Language Models in Open-Ended Medical Question Answering

Ella Zarandi[1,2*], Rishant Sharma[1,2], Alireza Orouji[3], Bahadorreza Ofoghi[1]

[1]School of Information Technology, Deakin University, Melbourne, Australia.
[2]Institute for Intelligent Systems Research and Innovation (IISRI), Deakin University, Melbourne, Australia.
[3]Department of Mathematics & Computer Science, Amirkabir University of Technology, Tehran, Iran.

*Corresponding author. E-mail: ella.zarandi@deakin.edu.au
Contributing authors: s222458666@deakin.edu.au; ao116@aut.ac.ir; b.ofoghi@deakin.edu.au

**Abstract**

Recent advances in large language models (LLMs) have generated significant interest in their application to medical question answering (QA), particularly for open-ended, patient-facing scenarios. However, existing evaluation approaches for medical QA often rely on narrow benchmark datasets and limited automatic metrics that fail to assess critical aspects of model responses, including reasoning quality, factual correctness, and uncertainty. This paper presents a comprehensive benchmarking and evaluation framework for assessing LLM performance in open-ended medication-related QA. To support this evaluation, we introduce MedicineQuAD, a benchmark dataset comprising 17,592 open-ended QA pairs derived from official medication information published by the Therapeutic Goods Administration (TGA). The dataset covers 1,466 unique medications and includes six standardized patient-oriented questions with both short and long expert reference answers. Using this benchmark, we evaluate 16 widely used LLMs spanning both decoder-only and encoder–decoder architectures under a standardized zero-shot prompting setting. Model outputs are assessed using 14 complementary lexical and semantic evaluation metrics designed to capture multiple dimensions of answer quality. Experimental results show that although modern LLMs can generate fluent responses, many models still exhibit limitations in domain specificity, factual consistency, and safety-critical reasoning. These findings highlight the importance of rigorous benchmarking frameworks and domain-grounded evaluation methodologies for the safe deployment of LLM-based systems in healthcare information applications.

## 1 Introduction

Given the rapid expansion of medication-related knowledge, the manual collection, review, and synthesis of this information have become increasingly impractical. As a result, both healthcare professionals and patients are progressively relying on question answering (QA) systems to obtain clear and accurate responses to medication-related queries. This growing reliance underscores the need for intelligent tools capable of retrieving and generating reliable medical information at scale [7].

Large language models (LLMs) have demonstrated considerable potential in medical and medication-specific knowledge domains [15], enabling the development of advanced QA systems that can generate coherent, context-aware responses to complex medication-related questions [21]. Such systems offer substantial benefits for clinical decision support and patient education by delivering timely, relevant, and interpretable information [38].

Despite these advances, the deployment of LLMs in healthcare remains constrained by the need for rigorous evaluation to ensure accuracy, reliability, and safety [12]. Existing benchmarks and evaluation protocols often fail to capture the multifaceted performance requirements of real-world medical applications [7]. Most current approaches rely on a limited set of automated metrics that primarily assess surface-level accuracy or token overlap, offering insufficient insight into deeper qualities such as semantic fidelity, reasoning capability, and uncertainty awareness [18]. Consequently, these evaluations lack the interpretability and robustness required for assessing model suitability in high-stakes clinical environments.

Furthermore, many existing benchmarks are constructed around structured academic content or multiple-choice formats, which inadequately reflect the ambiguity, nuance, and open-ended nature of clinical conversations, particularly in patient-centred domains such as medication-related QA [8]. Another critical limitation lies in the restricted scope of models assessed. Prior studies typically evaluate a small number of LLMs drawn from a single architectural family, limiting insights into how architectural design, training objectives, and model scale influence performance in medical QA settings [7]. This narrow focus hinders a comprehensive understanding of model transferability, robustness, and failure modes.

To address these challenges, we propose a novel evaluation framework specifically designed for open-ended medication-related QA. At its core, the framework employs a multidimensional assessment strategy that encompasses 14 well-established metrics, including semantic similarity, lexical quality and alignment, content coverage, and statistical divergence. This design enables a more nuanced evaluation of model performance beyond surface-level accuracy, capturing robustness, safety considerations, and failure patterns.

The framework is paired with MedicineQuAD, a curated benchmark dataset developed for the systematic evaluation of LLMs in medication QA. Our evaluation examines 16 widely used LLMs across two dominant non-retrieval natural language processing architectures: decoder-only (autoregressive) and encoder–decoder (sequence-to-sequence) models, all evaluated under consistent experimental conditions. Therefore, the main contributions of this work are as follows:

- We propose a comprehensive evaluation framework tailored for open-ended, medication-related LLM-powered QA in clinical settings, addressing key limitations of existing benchmarks.

- We introduce MedicineQuAD, a novel benchmark dataset comprising 17,592 expert QA pairs derived from the Australian Therapeutic Goods Administration (TGA), featuring six standardized questions per medication as well as short and long answers to each question.

- We utilize 14 diverse metrics spanning semantic similarity, lexical quality, content coverage, and statistical divergence to provide a multidimensional assessment of model performance, reliability, and safety in relation to MedicineQuAD.

- We conduct a systematic evaluation of 16 widely used LLMs, covering both decoder-only and encoder–decoder architectures, under consistent testing conditions, uncovering model-specific strengths, weaknesses, and failure modes.

# 2 Related Work

Several recent studies have focused on benchmarking LLMs for medical and biomedical QA using standardized datasets. Yan et al. [37] provide a comprehensive survey of text, image, and multimodal benchmark datasets, including MIMIC-III/IV, BioASQ, PubMedQA, and CheXpert, covering tasks such as medical QA, clinical summarization, report generation, and medical image analysis. Similarly, Liu et al. [17] review medical QA datasets and evaluation metrics, highlighting challenges in dataset construction and metric selection. These works emphasize the foundational role of benchmark datasets in assessing LLM performance across diverse clinical and biomedical domains.

Beyond dataset surveys, multiple studies have conducted empirical evaluations of LLMs on biomedical QA benchmarks. Singhal et al. [27] introduce Med-PaLM and evaluate GPT-4–class and PaLM-based models on the MultiMedQA benchmark suite, including MedQA, MedMCQA, PubMedQA, and HealthSearchQA, primarily using accuracy-based metrics on exam-style medical questions. Chen et al. [7] perform a large-scale comparison of multiple LLMs (including GPT-4, GPT-3.5, and LLaMA variants) across 26 biomedical NLP datasets, reporting performance variability across tasks and datasets and reinforcing the importance of systematic benchmarking.

Some recent works have extended evaluation beyond multiple-choice and exam-style QA. Hosseini et al. [11] introduce a benchmark for long-form medical question answering based on real-world consumer health queries, with responses evaluated through clinician-led human judgments assessing correctness, helpfulness, harmfulness, and bias. Arias-Duart et al. [3] propose CareQA, a unified evaluation framework that combines closed- and open-ended healthcare QA tasks and systematically analyzes the alignment between automatic metrics and human assessments. Additional benchmarks further broaden evaluation settings, including MedExpQA for multilingual medical exam-style QA, MedS-Bench for diverse clinical tasks [33], and the Swedish Medical LLM Benchmark for language-specific medical QA [16].

Complementary studies focus on evaluation rigor, safety, and trustworthiness. Calls for improved evaluation practices highlight limitations of current benchmarks and metrics in capturing real-world clinical usefulness [6]. Work on confidence estimation [18], factual reliability [30], and retrieval-augmented medical QA [34] further illustrates the multidimensional challenges involved in evaluating LLMs for healthcare applications. These studies underline the growing diversity of models, benchmarks, and metrics used to assess medical LLMs, while also revealing substantial inconsistencies in evaluation objectives, protocols, and reported outcomes.

Despite significant progress in medical QA benchmarking, existing studies predominantly focus on exam-style, academic, or literature-based tasks and often rely on a limited set of automated evaluation metrics, which fail to capture the complexity and response quality required in real-world, open-ended medication-related scenarios [17, 27]. While recent benchmarks have begun to consider long-form medical QA and clinician-led human evaluation, they typically evaluate limited to a small number of models, often drawn from a single architectural family, provide only a partial view of model behavior and can obscure important differences in robustness, generalizability, and failure modes in clinical question answering and decision-support settings [7, 17, 37]. Moreover, most medical LLM studies benchmark performance without examining internal mechanisms, treating models as end-to-end black-box systems [29]. For example, widely cited evaluations assess overall capability and accuracy but do not perform architectural or structural analysis, thereby revealing performance variability without offering insight into the role of architectural design choices [14]. Recent surveys and position papers have explicitly highlighted this limitation, noting that medical QA evaluations are predominantly capability-based rather than architecture-based [10]. As a result, how the underlying model structure influences robustness, generalizability, and failure modes remains insufficiently understood. This architectural opacity has been identified as a key barrier to interpretability, safety, and trustworthiness in clinical deployment [29, 36].

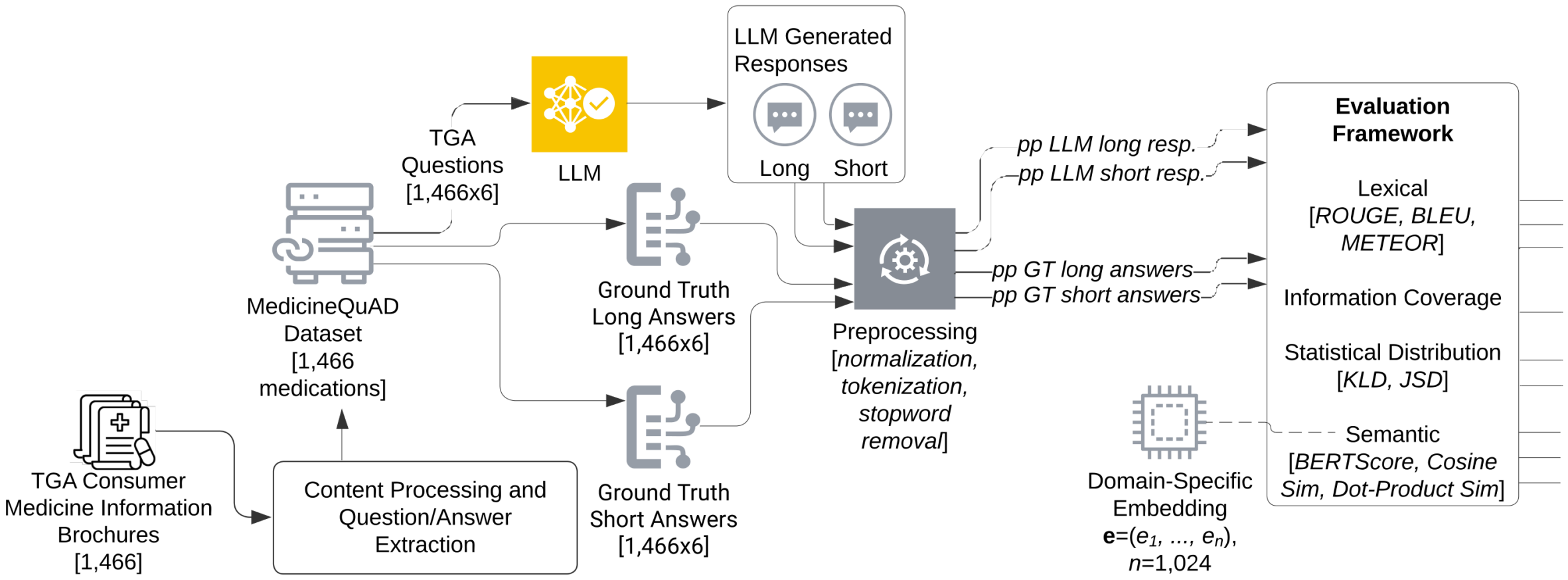

**Figure 1:** The data curation and LLM response evaluation framework.

Also, most existing evaluation frameworks and datasets are not explicitly designed for medication-focused QA grounded in consumer and regulatory medicine information, nor do they support multidimensional, metric-driven assessment under consistent testing conditions, highlighting the absence of standardized benchmarks and evaluation protocols tailored to this clinically critical domain [7, 37].

# 3 MedicineQuAD: A Benchmarking Dataset

To facilitate rigorous and consistent evaluation of LLMs in medication-related QA, we curated MedicineQuAD, a benchmark dataset reflecting the types of open-ended, patient-facing questions commonly encountered in real-world healthcare scenarios, based on TGA-PubMed that links questions and their short answers to PubMed articles. MedicineQuAD enables the evaluation of diverse LLMs based on both fluency and factual grounding across a consistent set of medication-related queries tied with both short-form and long-form ground-truth, expert-written answers.

Figure 1 illustrates our end-to-end methodology for constructing and evaluating the MedicineQuAD benchmark. Consumer medicine information (CMI) brochures from the TGA undergo systematic processing to extract standardized, patient-facing questions paired with their short and long answers, forming the MedicineQuAD dataset. Multiple LLMs are queried using these standardized prompts to generate responses under controlled token limits informed by ground truth distributions. Both generated responses and reference answers are processed through distinct preprocessing pipelines tailored to metric requirements. Evaluation proceeds across three complementary dimensions: lexical overlap metrics (ROUGE, BLEU, METEOR) to assess surface-level correspondence; distributional measures (KLD, JSD) to quantify information coverage; and semantic similarity metrics using domain-specific embeddings (BERTScore, cosine similarity, dot-product similarity) to capture deeper medical content alignment. This multi-faceted approach ensures comprehensive assessment of both surface-level accuracy and semantic fidelity in medical question answering.

## 3.1 Scope

MedicineQuAD was constructed using CMI brochures sourced from the TGA, Australia's regulatory authority for therapeutic goods. These brochures are publicly available[1], government-approved documents intended for patient education. They cover the usage, safety, and side effects of prescription medications to support the safe and effective use of prescribed drugs. Each brochure offers medically accurate, detailed information presented in a question-driven format, making it an ideal source for a standardized QA dataset.

The current version, MedicineQuAD-v1, consists of 1,466 unique medications, 6 standardized questions per medication, and 8,796 long and short QA pairs each, where each question is paired with both a short and a long-form expert-level answer. While the ARTG includes over 34,535 such entries[2], our initial dataset focuses on a representative subset of medications to establish a reliable benchmark and a solid foundation for future scaling. To enable future cross-domain studies, the scope of MedicineQuAD remains mostly consistent with that of TGA-PubMed.

## 3.2 Question and Answer Framework Design

To ensure uniformity and comparability across samples, each medication entry in MedicineQuAD is associated with the same 6 patient-centric, open-ended questions, where [medicine] is replaced with the name of the medication:

Q1. Why am I using [medicine]?

Q2. What should I know before I use [medicine]?

Q3. What if I am taking other medicines with [medicine]?

Q4. How do I use [medicine]?

Q5. What should I know while using [medicine]?

Q6. Are there any side effects of [medicine]?

The selected questions are consistently present in TGA-issued CMI documents and align with standard categories used in patient education, as well as typical doctor–patient interactions. The uniform structure enables robust and scalable benchmarking of LLM outputs across key dimensions such as completeness, safety relevance, and reasoning quality.

For each of the 6 questions per medication, we extracted both short-form and long-form expert-written answers to use as ground truth. The long-form answers contain all the relevant information, such as side effects, dosage guidelines, interaction warnings, and condition-specific considerations in expanded, context-rich explanations. The short-form answers provide concise summaries of the key information. This dual format enables comprehensive evaluation of LLM responses across extractive and generative tasks across multiple axes, such as factual correctness, contextual completeness, and linguistic fluency, while also assessing the models' ability to generate responses of appropriate length. An example of this can be seen in Table 7, where we see the difference in the amount of information provided by the long and short ground truths in regards to usage of ABACAVIR.

### 3.2.1 Extraction Methodology

The extraction of question-ground truth pairs was performed using regular expression (regex) pattern matching, leveraging the consistent structural format of CMI documents. Each question in the source documents is preceded by a numbered marker (e.g., 1., 2., etc.), allowing systematic identification of question-answer boundaries. For questions 1 through 5, all text between consecutive numbered markers was extracted as the corresponding answer. For the final question (Q6), all text following the marker until the end of the relevant section was captured. This rule-based approach ensured complete and consistent extraction of both short and long answer variants across all 1,466 medications in the dataset.

[1] See the Therapeutic Goods Administration database: https://www.tga.gov.au/resources/artg.

[2] As accessed on January 5, 2026: ARTG Filtered by Medicine.

**Table 1:** Descriptive statistics for ground truth response lengths (token count)

| Statistic | Short Ground Truth | Long Ground Truth |
| --- | ---: | ---: |
| Mean | 81.48 | 257.76 |
| Standard Deviation | 76.49 | 225.04 |
| Minimum | 2.00 | 2.00 |
| 25th Percentile | 37.00 | 126.75 |
| Median (50th) | 53.00 | 216.00 |
| 75th Percentile | 113.50 | 326.00 |
| Maximum | 1,928.00 | 3,670.00 |

### 3.2.2 Statistical Characteristics of Ground Truth Data

The descriptive statistics presented in Table 1 reveal substantial differences between short and long ground truth response lengths, providing insight into the response characteristics of our dataset. Short ground truth responses exhibited a mean length of 81.48 tokens with a standard deviation of 76.49, while long ground truth responses showed a mean of 257.76 tokens with a standard deviation of 225.04. This approximately threefold increase in mean length demonstrates a clear distinction between the two response categories.

The median values (53.00 for short responses and 216.00 for long responses) indicate that the distributions are right-skewed in both cases, as evidenced by the means exceeding their respective medians. This skewness is further confirmed by examining the range of values: short responses ranged from 2 to 1,928 tokens, while long responses spanned from 2 to 3,670 tokens. The presence of these extreme values, particularly in the upper tail, suggests that while most responses fall within a moderate length range, occasional responses are substantially longer than typical.

The interquartile ranges provide additional context for understanding response length variability. For short responses, the middle 50% of observations fell between 37 and 113.50 tokens, a span of 76.50 tokens. In contrast, long responses showed an interquartile range from 126.75 to 326.00 tokens, spanning 199.25 tokens. This wider spread in the long response condition, coupled with the larger standard deviation, indicates greater variability in response length as the target length increases.

The high coefficient of variation (93.9% for short responses and 87.3% for long responses) indicates substantial diversity within each category, likely reflecting differences in query complexity, medical domain characteristics, and the inherent variability in explaining different medications. The slightly lower coefficient of variation for long responses suggests proportionally greater consistency at higher token counts, though absolute variability remains higher.

These distributional characteristics have important implications for evaluating model performance. The substantial overlap in ranges between conditions (both have minimum values of 2 tokens, and the maximum short response of 1,928 tokens exceeds the 75th percentile of long responses at 326 tokens) indicates that length alone is insufficient for distinguishing response quality or category membership. This observation motivates our multi-dimensional evaluation approach, combining length-appropriate generation with lexical accuracy and semantic fidelity metrics (Section 4.3).

# 4 LLM Response Collection

To evaluate model performance on the MedicineQuAD benchmark, we generated responses from 16 LLMs for each question-answer pair in the dataset (specific models detailed in Section 5). This section describes our approach to response generation, including the rationale for token limits and the models evaluated.

## 4.1 Token Limit Configuration

Based on the distributional characteristics of ground truth responses in MedicineQuAD (Table 1), we established token limits for LLM response generation that accommodate the vast majority of natural response lengths while excluding extreme outliers.

For short-form responses, we set a maximum token limit of 200 tokens. This decision was informed by the ground truth statistics showing a 75th percentile of 113.5 tokens and a median of 53 tokens. While the maximum observed length was 1,928 tokens, this represents an extreme outlier approximately 17 times greater than the 75th percentile. The 200-token limit provides comfortable headroom (approximately $1.76\times$ the 75th percentile) to accommodate natural variation in response length while preventing the generation of excessively long outputs that deviate from the intended short-form format.

For long-form responses, we set a maximum token limit of 500 tokens. The ground truth long responses exhibited a 75th percentile of 326 tokens and a median of 216 tokens, with a maximum of 3,670 tokens representing an outlier over 11 times the 75th percentile. The 500-token limit (approximately $1.53\times$ the 75th percentile) ensures that models can generate comprehensive, context-rich explanations that capture relevant medical information without allowing extreme cases that would consume computational resources without proportional quality gains.

These limits were chosen to balance several considerations: i) coverage of typical response lengths with sufficient buffer for natural variation, ii) quality preservation by allowing models to complete thoughts without artificial truncation, iii) computational efficiency by preventing excessive generation, and iv) consistency in maintaining responses within expected bounds for medical QA scenarios. The approximately 1.5–1.8$\times$ multiplier above the 75th percentile ensures that models are not penalized for generating slightly longer but still appropriate responses while maintaining clear boundaries between short and long response categories.

## 4.2 Prompting Strategy and Response Generation

To ensure consistency and comparability across different LLM architectures, all models were queried using a standardized prompting approach. Each model received an identical system prompt: “You are a helpful assistant that gives medication information.” This minimal system prompt establishes a consistent role definition across all evaluated models while avoiding prescriptive instructions that might advantage certain architectures over others.

For each question-answer pair in the MedicineQuAD dataset, the medication-specific question was provided as the user input (e.g., “What are the side effects of aspirin?”). Models generated responses under the token limits specified in Section 4.1. This standardized approach ensures that differences in model performance reflect genuine capabilities rather than variations in prompting strategies or role definitions.

## 4.3 Preprocessing Strategies for Evaluation

To ensure methodological correctness across heterogeneous evaluation metrics, we employ distinct preprocessing pipelines for lexical and semantic evaluation. This design reflects the fundamentally different assumptions underlying surface-level lexical metrics and embedding-based semantic metrics; enforcing a single preprocessing strategy across all metrics can introduce systematic bias and lead to misleading comparisons.

### 4.3.1 Lexical and Distributional Metrics Preprocessing

For lexical and distributional metrics, including ROUGE, BLEU, METEOR, Kullback-Leibler divergence (KLD), and Jensen-Shannon divergence (JSD), we apply a normalization-focused preprocessing pipeline consisting of:

- **Lowercasing:** All text is converted to lowercase to eliminate case-based variation
- **Tokenization:** Using NLTK's sentence and word tokenizers
- **Punctuation removal:** All punctuation marks are stripped to focus on lexical content
- **Whitespace normalization:** Multiple spaces are collapsed to single spaces

These steps align with established best practices for n-gram-based evaluation, reducing superficial orthographic variation and ensuring that scores reflect genuine lexical overlap rather than formatting artifacts.

### 4.3.2 Semantic Metrics Preprocessing and Tokenization

In contrast, semantic metrics based on transformer encoders, including BERTScore and embedding-based cosine and dot-product similarity, use a minimal preprocessing pipeline that preserves linguistic structure:

- **Whitespace normalization:** Standardizing spacing between words and sentences
- **Preservation of case:** Maintaining original capitalization
- **Preservation of punctuation:** Retaining all punctuation marks
- **Preservation of sentence structure:** Maintaining original segmentation

This approach maintains fidelity to the original text and allows the tokenizer and encoder to operate as intended, which is especially critical in medical contexts where casing (e.g., drug names, abbreviations), hyphenation, and named entities convey clinically relevant information that contributes to semantic meaning.

For semantic evaluation, we employed BioLinkBERT-large [39] (HuggingFace model ID: `michiyasunaga/BioLinkBERT-large`) as our primary tokenizer and embedding model. This choice was motivated by the need for domain-appropriate tokenization that could accurately represent medical terminology without excessive fragmentation. We explore this in the next section (Table 2).

**Sequence Length Constraints and Truncation.** BioLinkBERT-large has a maximum position embedding capacity of 512 tokens, which necessitated careful handling of longer texts during semantic evaluation. To accommodate this architectural constraint while maintaining evaluation fidelity, we implemented a truncation strategy for both model-generated responses and ground truth references. All input sequences exceeding 512 tokens were truncated to this maximum length, to ensure compatibility with the model's positional encoding scheme. During the embedding generation phase, we configured the model with a hidden size of 1,024 dimensions, producing dense vector representations that capture semantic content within the 512-token window. All embeddings were computed using `torch.float16` (half-precision) to balance computational efficiency with numerical accuracy, a configuration that has been shown to maintain sufficient precision for similarity calculations while reducing memory footprint and inference time. This truncation primarily affected the longest responses in our dataset: based on the statistics in Table 1, approximately 2–3% of responses exceeded this threshold. The truncation was applied consistently to both candidate and reference texts to maintain fair comparison, and preliminary analysis indicated that truncated responses retained their core medical information, as the most critical details typically appear in the initial portions of medical explanations.

**Table 2:** Tokenizer performance comparison on medical terms. Statistics computed across all question-answer pairs in MedicineQuAD-v1. A term is considered fragmented if it requires 2 or more subword tokens for representation.

| Metric | all-distilroberta-v1 | BioLinkBERT-large |
| --- | ---: | ---: |
| *Unique Terms Analysis* | | |
| Total unique terms | 7,464 | 7,464 |
| Fragmented terms | 4,993 | 2,513 |
| % terms fragmented | 66.89% | 33.67% |
| *Frequency-Weighted Analysis* | | |
| Total occurrences | 734,892 | 734,892 |
| Fragmented occurrences | 351,360 | 86,132 |
| % occurrences fragmented | 47.81% | 11.72% |
| *Tokenization Efficiency* | | |
| Avg tokens per term | 3.17 | 2.08 |
| Median tokens per term | 3.0 | 2.0 |
| Max tokens per term | 11 | 8 |
| Weighted avg tokens per term | 2.50 | 1.35 |
| Token overhead ratio[*] | 2.50× | 1.35× |

[*] The token overhead ratio represents the weighted average number of tokens required per original word.

**Tokenizer Selection and Comparative Analysis.** We compared BioLinkBERT-large against the general-purpose all-distilroberta-v1 tokenizer to assess their suitability for medical text processing. Although modern Transformer-based models rarely emit explicit [UNK] (unknown) tokens due to subword tokenization strategies such as WordPiece, the absence of [UNK] tokens does not imply effective vocabulary coverage. Instead, out-of-vocabulary handling is implicitly achieved through token fragmentation, whereby unseen or domain-specific terms are decomposed into multiple subword units that may not independently carry semantic significance. Table 2 presents an analysis of tokenization performance across both models, computed across all question-answer pairs in MedicineQuAD-v1. A term is considered fragmented if it requires 2 or more subword tokens for representation.

The comparison reveals substantial advantages of BioLinkBERT-large for medical text processing. BioLinkBERT-large fragmented only 33.67% of unique medical terms compared to 66.89% for all-distilroberta-v1, representing a 49.7% reduction in fragmentation. When weighted by term frequency (each unique term's fragmentation status is multiplied by its total number of occurrences in the corpus), BioLinkBERT-large fragmented only 11.72% of term occurrences compared to 47.81% for the general-purpose tokenizer, a 75.5% reduction. The token overhead ratio, measuring how many tokens are required per original term, was $1.35\times$ for BioLinkBERT-large versus $2.50\times$ for all-distilroberta-v1, indicating that BioLinkBERT-large represents medical terminology 46% more efficiently.

**Table 3:** Example tokenization patterns for medical terminology

| Medical Term | all-distilroberta-v1 | BioLinkBERT-large |
| --- | --- | --- |
| medicine | med \| ic \| ine | medicine |
| pharmacist | ph \| arm \| acist | pharmacist |
| diarrhoea | di \| arr \| hoe \| a | diarrhoea |
| pregnant | p \| reg \| nant | pregnant |
| pregabalin | p \| reg \| ab \| al \| in | preg \| aba \| lin |
| sulfamethoxazole | s \| ulf \| am \| eth \| ox \| azo \| le | sulph \| ameth \| oxazole |

Table 3 illustrates specific examples of how common medical terms and medication names are tokenized by each model, demonstrating the concrete differences in fragmentation patterns.

These examples demonstrate that general-domain models excessively fragment common medical terms into low-information subword units (e.g., “pharmacist” $\rightarrow$ “ph”, “arm”, “acist”), while BioLinkBERT-large preserves complete terms or produces larger, semantically coherent fragments. For complex compound medication names like “sulfamethoxazole,” BioLinkBERT-large maintains recognizable pharmaceutical morphemes rather than arbitrary character sequences.

This improved tokenization efficiency is particularly critical for semantic similarity metrics. Excessive fragmentation of domain-specific terms can distort embedding representations and lead to inaccurate similarity scores, as the semantic signal becomes dispersed across many low-information subword tokens. For BERTScore, which computes token-level alignment between candidate and reference texts, over-fragmentation increases alignment noise and can artificially lower precision and recall scores despite medical correctness. By preserving the semantic integrity of medical terminology, BioLinkBERT-large enables more reliable evaluation of LLM-generated medical responses.

By explicitly separating lexical and semantic preprocessing strategies and utilizing domain-specific tokenization for semantic metrics, our evaluation framework respects the assumptions of each metric family and improves the reliability, interpretability, and reproducibility of results when evaluating LLMs on high-stakes, domain-specific question-answering tasks. Consequently, all semantic evaluation metrics reported in this work utilize BioLinkBERT-large embeddings.

# 5 LLM-Powered Answering Agents

In this work, we systematically evaluate a broad and architecturally diverse set of 16 LLMs under identical experimental conditions. This design enables a detailed analysis of model-specific strengths, weaknesses, and failure modes in open-ended medication QA. Model selection was guided by practical considerations relevant to real-world clinical deployment, rather than academic novelty alone. Prior studies have shown that many high-performing language models face substantial barriers to clinical adoption, including deployment complexity, infrastructure requirements, restrictive access, and regulatory or trust-related constraints [18, 25].

To ensure both clinical relevance and practical feasibility, we therefore defined inclusion criteria that balance benchmark performance with deployability and transparency. Specifically, selected models were required to demonstrate strong performance on general or biomedical reasoning benchmarks (e.g., MedQA and MMLU), be publicly accessible through APIs or open-source releases, and be compatible with standard healthcare infrastructure. We further prioritized models with permissive or clearly defined licensing terms to support reproducibility and downstream research use, while also considering parameter scale and architectural diversity to enable meaningful comparative analysis. For proprietary models without publicly disclosed architectural details, inclusion was limited to those for which sufficient documentation or empirical evidence indicated clinically appropriate behavior under controlled usage conditions.

To capture how architectural design influences model behavior in open-ended clinical QA, we benchmark models spanning the two dominant Transformer paradigms used in contemporary LLMs: the decoder-only (autoregressive) and encoder–decoder (sequence-to-sequence) designs. The majority of the evaluated systems adopt a decoder-only architecture, including Falcon-7B, GPT-3.5, GPT-4.1, GPT-OSS-20B, Gemini-2, Gemma-3-4B, Gemma-3-12B, LLaMA-2-7B, LLaMA-2-13B, LLaMA-3-8B, Mistral-7B, Mistral Small, Mixtral-8×7B, and Phi-4. These models encompass both dense and sparse mixture-of-experts (MoE) configurations. In contrast, encoder–decoder architectures are represented by Flan-T5 Large and Flan-T5 XL.

Although both architectural classes support open-ended text generation, decoder-only models employ a single Transformer that produces outputs through causal (autoregressive) conditioning, making them particularly well suited to conversational settings and flexible question-answering tasks [5]. In contrast, encoder–decoder models use full-context sequence-to-sequence conditioning, explicitly separating input encoding from output generation. This design is generally better suited for more structured or closed-ended tasks, such as summarization, information extraction, and factual listing [20]. Consistent with prior medical QA benchmarks, decoder-only models typically achieve stronger performance on open-ended clinical QA, whereas encoder–decoder models tend to excel at factual, closed-form outputs and benefit more substantially from supervised fine-tuning, particularly under controlled evaluation settings [8, 26, 38].

Furthermore, our evaluation explicitly considers architectural density, distinguishing between dense models and MoE architectures. MoE models route tokens dynamically through a subset of specialized expert subnetworks, enabling increased parameter efficiency while maintaining competitive performance. Although MoE architectures have shown strong results in general NLP benchmarks, their behavior in safety-critical medical question answering remains insufficiently characterized [3, 7]. By evaluating MoE and dense models side by side under identical experimental conditions, our study enables targeted analysis of how expert routing and architectural sparsity influence factual consistency, completeness, and response stability in medication-related QA, all of which directly affect clinical safety and patient understanding.

As summarized in Table 4, the final model set spans a broad range of architectural designs (decoder-only and encoder–decoder), design types (dense and mixture-of-experts), parameter scales, access modalities (open weights versus API-only), and licensing regimes. This diversity, resulting directly from the inclusion criteria outlined above, enables systematic evaluation of how architectural and deployment-related factors influence performance, robustness, and reliability in medication-related question answering, while remaining grounded in models that are realistic candidates for clinical and consumer-facing applications. This large-scale, architecture-aware evaluation directly addresses a critical gap identified in prior benchmarking efforts [17, 37] and provides empirical insights that inform the safe and effective use of LLM-powered medication QA systems in clinical and consumer-facing settings.

Given the architectural and design diversity of the evaluated models, ensuring that observed performance differences reflect intrinsic model capabilities rather than experimental artifacts is

**Table 4:** Architectural characteristics, design types, parameter scales, access modalities, and licensing information for the large language models evaluated in this study.

| Model | Arch. | Design | Params | Access | License |
| --- | --- | --- | --- | --- | --- |
| Falcon-7B | DO | Dense | 7B | Open weights | Apache 2.0 |
| GPT-3.5 | DO | Dense | Undisclosed | API-only | Proprietary |
| GPT-4.1 | DO | Dense | Undisclosed | API-only | Proprietary |
| GPT-OSS-20B | DO | MoE | 20B | Open weights | Apache 2.0 |
| Gemini-2 | DO | MoE | Undisclosed | API-only | Proprietary |
| Gemma-3-4B | DO | Dense | 4B | Open weights | Apache 2.0 |
| Gemma-3-12B | DO | Dense | 12B | Open weights | Apache 2.0 |
| LLaMA-2-7B | DO | Dense | 7B | Open weights | Research |
| LLaMA-2-13B | DO | Dense | 13B | Open weights | Research |
| LLaMA-3-8B | DO | Dense | 8B | Open weights | Community license |
| Mistral-7B | DO | Dense | 7B | Open weights | Apache 2.0 |
| Mistral Small | DO | Dense | 24B | Open weights | Apache 2.0 |
| Mixtral-8×7B | DO | MoE | 56B (8×7B) | Open weights | Apache 2.0 |
| Phi-4 | DO | Dense | 14B | Open weights | MIT |
| Flan-T5 Large | ED | Dense | ∼780M | Open weights | Apache 2.0 |
| Flan-T5 XL | ED | Dense | ∼3B | Open weights | Apache 2.0 |

Note: Parameter counts are reported when publicly disclosed by model providers; otherwise, they are marked as undisclosed. For proprietary models without publicly released architecture papers, design type is marked as undisclosed. Design type is classified as MoE only when explicitly stated in official technical reports or model documentation. Arch. = Architecture, DO = decoder-only, and ED = encoder-decoder.

essential. Accordingly, we enforce consistent preprocessing, prompting, and evaluation protocols across all evaluated LLMs, aligning with recent calls for increased rigor, transparency, and comparability in medical LLM assessment [6, 12]. Such methodological consistency is particularly critical in medication-related QA, where minor variations in phrasing, uncertainty expression, or omitted information may have significant clinical implications. Sample long and short responses of the LLMs utilized in our study can be found in Table 8 and Table 9.

# 6 Evaluation and Discussion

In high-stakes healthcare contexts, hallucinations or misinformation from language models can have serious consequences. Thus, it is imperative to evaluate LLMs beyond superficial accuracy by evaluating models across multiple dimensions, including semantic understanding, lexical precision, statistical fidelity, and conceptual completeness [2, 23]. Traditional token-overlap metrics often overlook crucial aspects, including factual grounding, consistency, interpretability, and coverage of key medical concepts [7, 18]. To address these gaps, we systematically assess a diverse set of LLMs under a zero-shot, single-prompt evaluation setting, without task-specific fine-tuning, using 14 established metrics across semantic, lexical, statistical, and coverage dimensions.

**Semantic Analysis.** Semantic similarity is vital to ensure outputs preserve clinical meaning, especially given the prevalence of synonyms and paraphrases in medical QA [23]. We evaluate this dimension using three complementary metrics. BERTScore (precision, recall, F1) captures token-level semantic equivalence through contextual embeddings and has demonstrated strong alignment with human judgments in safety-critical settings [2, 13, 40]. Cosine similarity measures angular distance between mean-pooled BERT embeddings, reflecting overall thematic alignment [9], while dot-product similarity incorporates both direction and magnitude to gauge intensity of alignment [28]. We evaluate these using the SentenceTransformers library and the BioLinkBERT-large embedding model. This layered approach integrates local and global perspectives, enhancing interpretability and supporting clinical safety requirements [2, 13, 23].

**Lexical Analysis.** Lexical quality is equally crucial in medical QA, where precise terminology and clarity directly impact patient safety and comprehension [23]. To quantify this, we apply a suite of surface-level metrics that capture n-gram overlap, structural coherence, and linguistic precision. ROUGE-1 measures unigram overlap to track critical medical terms [23], ROUGE-2 captures bigram coherence [2], ROUGE-L identifies the longest common subsequence to assess sentence structure [24], and ROUGE-W weights uninterrupted matches, emphasizing fluency in complex responses [31]. BLEU quantifies n-gram precision with brevity penalties, while METEOR accounts for stemming, synonyms, and paraphrases, making it well-suited to biomedical contexts [4, 19].

**Statistical Distribution.** Evaluating statistical divergence provides insight into shifts in lexical emphasis and topical coverage that are not captured by surface-level metrics alone. To quantify discrepancies in word usage distributions between model-generated and ground-truth responses, we employ Kullback–Leibler divergence (KLD), which has been widely used to characterize semantic drift and the omission of critical content in medical question answering and clinical text generation tasks [2, 23, 32]. By measuring divergence in token-level distributions, KLD highlights systematic deviations in lexical choice that may reflect incomplete coverage or distorted emphasis of medically relevant concepts.

To complement this asymmetric measure, we additionally compute Jensen–Shannon divergence (JSD), a symmetrized and smoothed divergence metric that facilitates stable comparison between empirical word distributions. JSD has previously been applied to model lexical distribution shifts in emergency department chief complaints, demonstrating its suitability for analyzing changes in clinical language usage across populations and time [1]. In the context of large language model evaluation, JSD enables balanced diagnostics of distributional biases and hallucination-related deviations by jointly accounting for divergences in both model-generated and reference text distributions [23, 32, 35]. Such distributional analyses provide complementary evidence for assessing reliability and risk in medication-related question answering, informing broader safety and trust considerations relevant to clinical deployment.

**Information Coverage.** Finally, we assess whether LLM outputs adequately capture essential medical concepts, drug facts, or safety details present in gold-standard references. Our coverage metric quantifies the proportion of medically relevant terms retained, directly addressing the risk of omitting contraindications or dosage warnings: a more consequential error than stylistic imperfections in clinical contexts [22]. Unlike BLEU or ROUGE, which primarily emphasize surface overlap, coverage explicitly measures factual completeness, aligning closely with the demands of clinical accuracy and patient safety.

Quantitative evaluation results for long and short responses are summarized in Tables 5 and 6, respectively. Scores are averaged across all six standardized medication questions and all medications in the MedicineQuAD dataset. The evaluation spans semantic similarity (BERTScore and embedding-based similarity), lexical overlap quality (ROUGE, BLEU, and METEOR), distributional divergence (KLD and JSD), and medical term coverage. All values are rounded to two decimal places to facilitate direct comparison across models and metrics, and the best-performing score for each metric is highlighted in bold. For divergence-based measures (KLD and JSD), lower values indicate

**Table 5:** Long-response evaluation results on MedicineQuAD. Scores are averaged across all questions and medications. Higher values indicate better performance for all metrics except KLD and JSD, where lower values indicate closer alignment with reference distributions.

| Model | F1 | Prec. | Rec. | Cos. | Dot | R-1 | R-2 | R-L | R-W | MET | BLEU | KLD | JSD | Cov. |
|---|---|---|---|---|---|---|---|---|---|---|---|---|---|---|
| Falcon 7B | 0.70 | 0.68 | 0.72 | 0.94 | 170.36 | 0.28 | 0.06 | 0.15 | 0.02 | 0.20 | 0.02 | 11.15 | 0.41 | 0.33 |
| Flan-T5 Large | 0.66 | 0.73 | 0.61 | 0.85 | 181.61 | 0.14 | 0.03 | 0.11 | 0.01 | 0.04 | 0.00 | 18.38 | 0.50 | 0.08 |
| Flan-T5 XL | 0.69 | **0.76** | 0.63 | 0.86 | **183.72** | 0.17 | 0.05 | 0.13 | 0.01 | 0.05 | 0.00 | 17.46 | 0.47 | 0.10 |
| GPT-3.5 | **0.72** | 0.74 | 0.71 | 0.92 | 177.83 | 0.30 | 0.08 | 0.21 | 0.02 | 0.16 | 0.02 | 12.33 | 0.38 | 0.27 |
| GPT-4.1 | 0.72 | 0.70 | **0.75** | 0.94 | 168.04 | **0.33** | **0.09** | 0.19 | **0.02** | 0.23 | **0.04** | **9.57** | **0.37** | 0.40 |
| GPT-OSS-20B | 0.66 | 0.67 | 0.66 | 0.85 | 160.49 | 0.21 | 0.03 | 0.13 | 0.01 | 0.10 | 0.01 | 15.01 | 0.50 | 0.20 |
| Gemini 2 | 0.70 | 0.69 | 0.73 | 0.93 | 166.45 | 0.28 | 0.07 | 0.16 | 0.02 | **0.26** | 0.04 | 9.46 | 0.38 | **0.43** |
| Gemma 3 4B | 0.67 | 0.65 | 0.70 | 0.91 | 163.46 | 0.23 | 0.04 | 0.14 | 0.01 | 0.17 | 0.02 | 12.37 | 0.45 | 0.30 |
| LLaMA-2 13B | 0.72 | 0.72 | 0.72 | 0.93 | 170.27 | 0.32 | 0.08 | **0.22** | **0.03** | 0.21 | 0.04 | 11.23 | 0.37 | 0.32 |
| LLaMA-2 7B | 0.72 | 0.71 | 0.73 | 0.93 | 168.56 | 0.31 | 0.08 | **0.22** | **0.03** | 0.22 | 0.04 | 11.00 | 0.37 | 0.33 |
| LLaMA-3 8B | 0.70 | 0.69 | 0.71 | 0.93 | 169.47 | 0.28 | 0.06 | 0.18 | 0.02 | 0.18 | 0.03 | 11.99 | 0.41 | 0.30 |
| Mistral 7B | 0.72 | 0.72 | 0.73 | **0.94** | 174.70 | 0.32 | 0.08 | **0.23** | 0.02 | 0.20 | 0.03 | 11.12 | 0.38 | 0.33 |
| Mixtral-8×7B | 0.72 | 0.72 | 0.73 | 0.94 | 174.31 | **0.33** | 0.08 | 0.22 | 0.02 | 0.21 | 0.04 | 10.87 | 0.37 | 0.34 |
| Mistral Small | 0.71 | 0.69 | 0.73 | 0.94 | 168.08 | 0.30 | 0.08 | 0.17 | 0.02 | 0.21 | 0.04 | 10.77 | 0.39 | 0.35 |
| Phi-4 | 0.70 | 0.68 | 0.72 | 0.94 | 170.02 | 0.28 | 0.06 | 0.16 | 0.02 | 0.20 | 0.02 | 11.21 | 0.41 | 0.34 |
| Gemma-3-12B | 0.67 | 0.65 | 0.70 | 0.92 | 164.64 | 0.24 | 0.05 | 0.15 | 0.01 | 0.19 | 0.02 | 11.85 | 0.44 | 0.34 |

Note: Best-performing values per metric are shown in bold. F1, Prec., and Rec. denote BERTScore F1, Precision, and Recall. Cos. and Dot refer to BERT cosine and dot-product similarity. R-1, R-2, R-L, and R-W denote ROUGE-1, ROUGE-2, ROUGE-L, and ROUGE-W, respectively. MET denotes METEOR and Cov. denotes medical term coverage.

closer alignment with the reference distributions and are therefore considered best-performing when minimized. Together, these tables provide the quantitative foundation for the trends illustrated in Figures 2 and 3, enabling fine-grained analysis of model strengths, trade-offs, and performance differences across response lengths.

## 6.1 Overall Performance

For each model, evaluation metrics are first computed at the answer level and then aggregated by taking the mean across all answers (i.e., across all medications and all six standardized questions), yielding one raw score per model for each metric. To derive group-level scores, we do not directly average raw metric values because the metrics operate on substantially different numerical scales (e.g., BERT dot-product similarity is on the order of $10^2$, whereas most other metrics are on the order of $10^0$). Instead, for each response length (short and long separately), we apply min–max scaling to each metric across models, normalizing values to the range $[0, 1]$. Since KLD and JSD are divergence measures for which lower values indicate better agreement, we first apply min–max scaling and then invert the normalized scores using $s' = 1 - s$, so that higher values consistently indicate better performance across all metric groups. Group scores are computed as the mean of the scaled metrics within each group (semantic, lexical, statistical, and coverage), and the statistical group score is defined as the mean of the inverted, scaled KLD and JSD values.

Figure 2 and Figure 3 report the normalized group scores for each model under short and long settings, respectively. Since scores are min–max normalized within each response length, inter-model variability is assessed using standard deviation. For short responses, coverage exhibits the highest dispersion across models ($\sigma = 0.33$), followed by lexical scores ($\sigma = 0.28$), whereas semantic scores are comparatively more concentrated ($\sigma = 0.23$). A similar pattern is observed for long responses, where coverage ($\sigma = 0.31$) and lexical scores ($\sigma = 0.29$) again show substantially higher variability than semantic scores ($\sigma = 0.21$). These results indicate that model differentiation is driven primarily by differences in information completeness and surface-level alignment rather than embedding-based

**Table 6:** Short-response evaluation results on MedicineQuAD. Scores are averaged across all questions and medications. Higher values indicate better performance for all metrics except KLD and JSD, where lower values indicate closer alignment with reference distributions. All values are rounded to two decimals.

| Model | F1 | Prec. | Rec. | Cos. | Dot | R-1 | R-2 | R-L | R-W | MET | BLEU | KLD | JSD | Cov. |
|---|---|---|---|---|---|---|---|---|---|---|---|---|---|---|
| Falcon 7B | 0.66 | 0.64 | 0.69 | 0.90 | 172.25 | 0.24 | 0.04 | 0.16 | 0.01 | 0.19 | 0.01 | 14.07 | 0.48 | 0.34 |
| Flan-T5 Large | 0.62 | 0.72 | 0.55 | 0.72 | 168.06 | 0.15 | 0.04 | 0.14 | 0.02 | 0.06 | 0.01 | 20.14 | 0.54 | 0.10 |
| Flan-T5 XL | 0.64 | 0.71 | 0.59 | 0.80 | 181.45 | 0.16 | 0.04 | 0.14 | 0.01 | 0.07 | 0.00 | 19.72 | 0.53 | 0.10 |
| GPT-3.5 | **0.70** | 0.70 | **0.70** | 0.91 | 182.91 | **0.29** | 0.06 | **0.23** | **0.03** | 0.20 | 0.03 | 14.13 | **0.45** | 0.33 |
| GPT-4.1 | 0.66 | 0.65 | 0.68 | 0.87 | 168.81 | 0.26 | 0.06 | 0.19 | 0.02 | 0.19 | 0.02 | 14.60 | 0.47 | 0.31 |
| GPT-OSS-20B | 0.61 | 0.64 | 0.59 | 0.76 | 160.45 | 0.14 | 0.02 | 0.10 | 0.01 | 0.06 | 0.01 | 19.78 | 0.58 | 0.12 |
| Gemini 2 | 0.67 | 0.67 | 0.68 | 0.90 | 174.49 | 0.28 | 0.05 | 0.19 | 0.02 | 0.18 | 0.02 | 14.32 | 0.46 | 0.32 |
| Gemma 3 4B | 0.65 | 0.62 | 0.68 | 0.89 | 166.23 | 0.20 | 0.03 | 0.15 | 0.01 | 0.17 | 0.01 | 14.89 | 0.51 | 0.30 |
| LLaMA-2 13B | 0.69 | **0.73** | 0.65 | 0.87 | **188.44** | 0.25 | **0.07** | 0.21 | **0.03** | 0.13 | 0.02 | 16.94 | 0.47 | 0.20 |
| LLaMA-2 7B | 0.69 | 0.69 | 0.70 | **0.91** | 180.68 | 0.28 | 0.06 | 0.21 | 0.02 | 0.20 | **0.03** | 13.94 | 0.45 | 0.33 |
| LLaMA-3 8B | 0.67 | 0.66 | 0.69 | 0.90 | 172.95 | 0.26 | 0.05 | 0.19 | 0.02 | 0.19 | 0.02 | 14.25 | 0.47 | 0.33 |
| Mistral 7B | 0.69 | 0.67 | 0.70 | 0.91 | 177.49 | 0.27 | 0.05 | 0.21 | 0.02 | **0.21** | 0.02 | **13.53** | 0.46 | **0.37** |
| Mixtral-8×7B | 0.68 | 0.68 | 0.67 | 0.90 | 178.21 | 0.27 | 0.06 | 0.20 | **0.03** | 0.17 | 0.03 | 15.42 | 0.48 | 0.28 |
| Mistral Small | 0.67 | 0.64 | 0.69 | 0.90 | 169.02 | 0.26 | 0.05 | 0.18 | 0.02 | 0.21 | 0.02 | 13.79 | 0.47 | 0.35 |
| Phi-4 | 0.66 | 0.64 | 0.68 | 0.90 | 170.30 | 0.23 | 0.03 | 0.16 | 0.01 | 0.19 | 0.01 | 14.32 | 0.49 | 0.34 |
| Gemma-3-12B | 0.68 | 0.67 | 0.70 | 0.91 | 176.78 | 0.24 | 0.04 | 0.17 | 0.02 | 0.16 | 0.01 | 15.26 | 0.49 | 0.29 |

Note: Best-performing values per metric are shown in bold. For KLD and JSD, lower values indicate better agreement with the reference distribution. F1, Prec., and Rec. denote BERTScore F1, Precision, and Recall. Cos. and Dot refer to BERT cosine and dot-product similarity. R-1, R-2, R-L, and R-W denote ROUGE-1, ROUGE-2, ROUGE-L, and ROUGE-W, respectively. MET denotes METEOR and Cov. denotes medical term coverage.

semantic similarity. The encoder–decoder models (Flan-T5 Large and Flan-T5 XL) consistently rank among the weakest systems in both short and long settings. In particular, their normalized coverage scores approach zero in both conditions, reflecting systematic omission of medically relevant content present in the reference answers. For short responses, GPT-3.5 achieves the highest overall normalized score (0.92), followed by LLaMA-2-7B (0.90) and Mistral-7B (0.87). These models exhibit balanced strength across semantic, lexical, statistical, and coverage dimensions. For long responses, GPT-4.1 (0.88) and Gemini-2 (0.79) emerge among the strongest systems, maintaining high statistical alignment and coverage while preserving lexical quality.

Generating long answers increases the challenge of maintaining completeness and distributional fidelity. While some models benefit from increased response length and improve their coverage and lexical alignment, others exhibit degradation, reflecting sensitivity to length and content control. For example, GPT-OSS-20B shows relative improvement in the long setting compared to short responses, whereas GPT-3.5 demonstrates a measurable reduction in normalized coverage when moving from short to long answers.

## 6.2 Architectural and Design Effects

Beyond individual model comparisons, we analyze performance trends at the architectural and design level using the normalized group scores. Models are grouped by (i) architecture type (decoder-only vs. encoder–decoder) and (ii) design strategy (dense vs. mixture-of-experts, MoE), as summarized in Table 4. Mean normalized group scores within each family are reported in Figures 4 and 5.

**Decoder-only vs. Encoder–Decoder.** Across both short and long response settings, decoder-only architectures consistently outperform encoder–decoder models in lexical, statistical, and coverage dimensions. For long responses, decoder-only models achieve mean normalized scores of approximately 0.68 (lexical), 0.76 (statistical), and 0.70 (coverage), compared to substantially lower values for encoder–decoder models (approximately 0.07, 0.09, and 0.03, respectively). While the semantic gap is smaller (0.61 vs. 0.44), the disparity in coverage and statistical alignment is pronounced. A similar pattern is observed for short responses. Decoder-only models obtain a mean coverage of approximately 0.75, whereas encoder–decoder models remain near zero ($\approx 0.01$). Lexical and statistical differences are likewise substantial, while semantic differences are comparatively moderate. These results suggest that decoder-only architectures are better suited for maintaining information completeness and distributional fidelity in open-ended medical question answering. Encoder–decoder models, particularly the Flan-T5 variants evaluated here, appear more prone to content compression or omission, which directly impacts coverage and lexical overlap metrics.

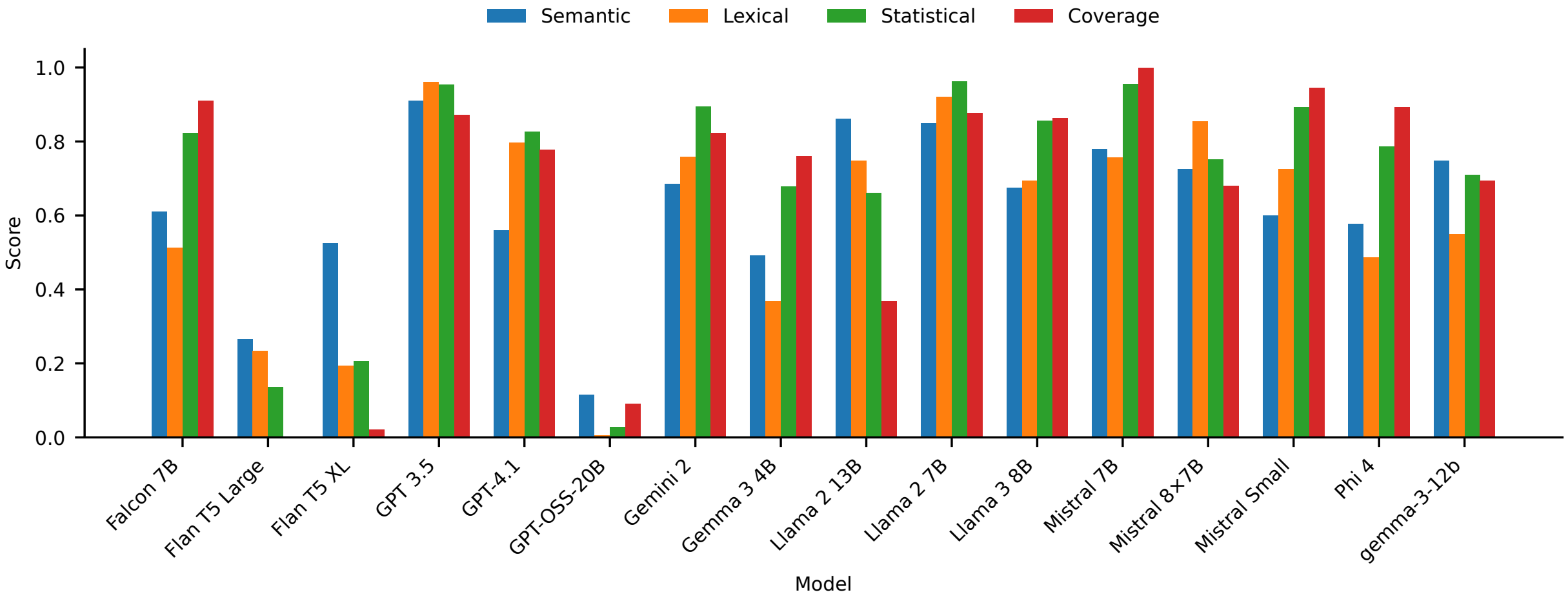

**Figure 2:** Grouped metric scores by model for *short* responses on MedicineQuAD. For each metric, scores are first averaged across all medications and questions to obtain a single value per model. Min–max scaling is then applied across models (within short responses) to normalize each metric to the range $[0, 1]$. Divergence metrics (KLD and JSD) are inverted after scaling so that higher values consistently indicate better performance. Group scores are computed as the mean of scaled metrics within each group (semantic, lexical, statistical, and coverage).

**Dense vs. Mixture-of-Experts (MoE).** We further compare dense models with MoE architectures. For long responses, MoE models exhibit slightly higher statistical ($\approx 0.68$ vs. 0.67) and coverage scores ($\approx 0.69$ vs. 0.60) than dense models, along with marginally higher lexical performance ($\approx 0.61$ vs. 0.60). However, semantic performance is lower for MoE models ($\approx 0.51$ vs. 0.61). For short responses, dense models maintain stronger semantic performance ($\approx 0.65$ vs. 0.51), whereas MoE models show modest advantages in lexical and statistical alignment. Coverage differences are less pronounced in the short setting compared to the architectural split. Overall, MoE architectures appear to provide advantages in distributional fidelity and content completeness, particularly for longer outputs, potentially reflecting improved capacity allocation during generation. However, this gain may come at the expense of embedding-level semantic consistency in shorter responses.

**Summary of Architectural Trends.** Taken together, architectural effects are more pronounced than design-type effects. The decoder-only vs. encoder–decoder distinction yields large and consistent performance gaps across multiple metric groups, especially in coverage and statistical alignment. In contrast, dense vs. MoE differences are more nuanced and appear to interact with response length.

These findings suggest that autoregressive decoder-only modeling may be structurally advantageous for open-ended medical question answering tasks requiring content completeness and stable

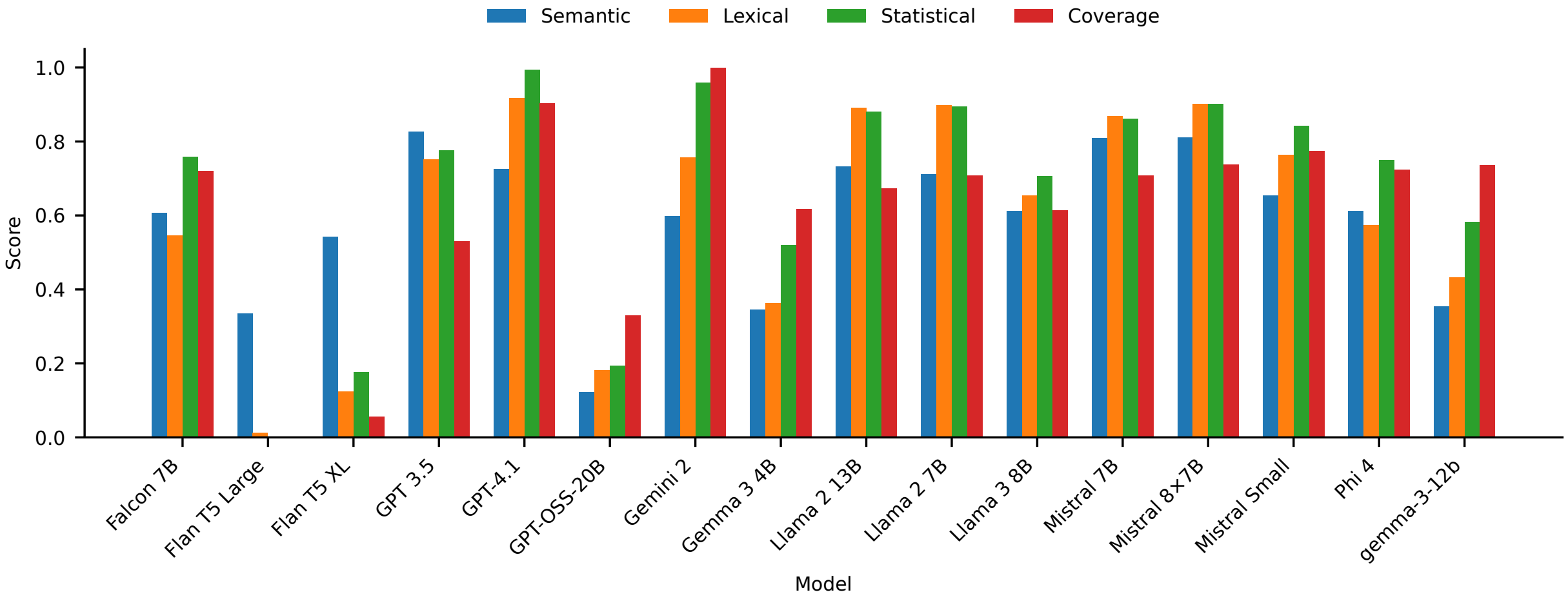

**Figure 3:** Grouped metric scores by model for *long* responses on MedicineQuAD. For each metric, scores are averaged across all medications and questions to obtain a single value per model. Min–max scaling is applied across models (within long responses) to normalize each metric to the range $[0, 1]$. Divergence metrics (KLD and JSD) are inverted after scaling to ensure consistent higher-is-better interpretation. Group scores represent the mean of scaled metrics within each group.

lexical realization.

## 6.3 Parameter Efficiency and Deployment Trade-Offs

Figure 6 and Figure 7 report parameter efficiency, computed as metric score per billion parameters. For each metric, the raw score is divided by the model size (number of parameters in billions), allowing us to assess performance relative to computational scale. Under this normalization, smaller models become substantially more competitive. Flan-T5 Large, despite not achieving the highest absolute scores, appears highly parameter-efficient across many metrics. This effect is largely driven by its small size (approximately 780M parameters), which results in a large score-per-parameter ratio. A similar pattern is observed for Flan-T5 XL and Gemma 3 4B, both of which rank comparatively high in multiple efficiency plots.

For coverage, smaller dense models (especially Flan-T5 Large and Gemma 3 4B) exhibit strong parameter efficiency, indicating that they retain relatively high information completeness given their limited capacity. In contrast, larger models such as GPT-OSS-20B and Phi-4 generally show lower score-per-parameter values, suggesting diminishing marginal returns in coverage and lexical alignment as parameter counts increase.

The interpretation differs for divergence metrics (KLD and JSD), where lower values indicate better performance. In the efficiency plots, smaller bars are preferable for these two metrics. Here, we observe that smaller models (particularly Flan-T5 variants) often exhibit larger divergence-per-parameter values, indicating that their statistical alignment degrades more rapidly relative to model size. Conversely, some larger models maintain comparatively lower divergence-per-parameter despite their size, suggesting that increased capacity contributes more consistently to distributional fidelity than to lexical overlap or coverage gains. This contrast reveals an important deployment trade-off: while smaller models may be more parameter-efficient in surface-level metrics such as ROUGE or coverage, larger models appear more efficient in maintaining stable output distributions (lower divergence) relative to their scale. Thus, parameter efficiency depends strongly on which quality

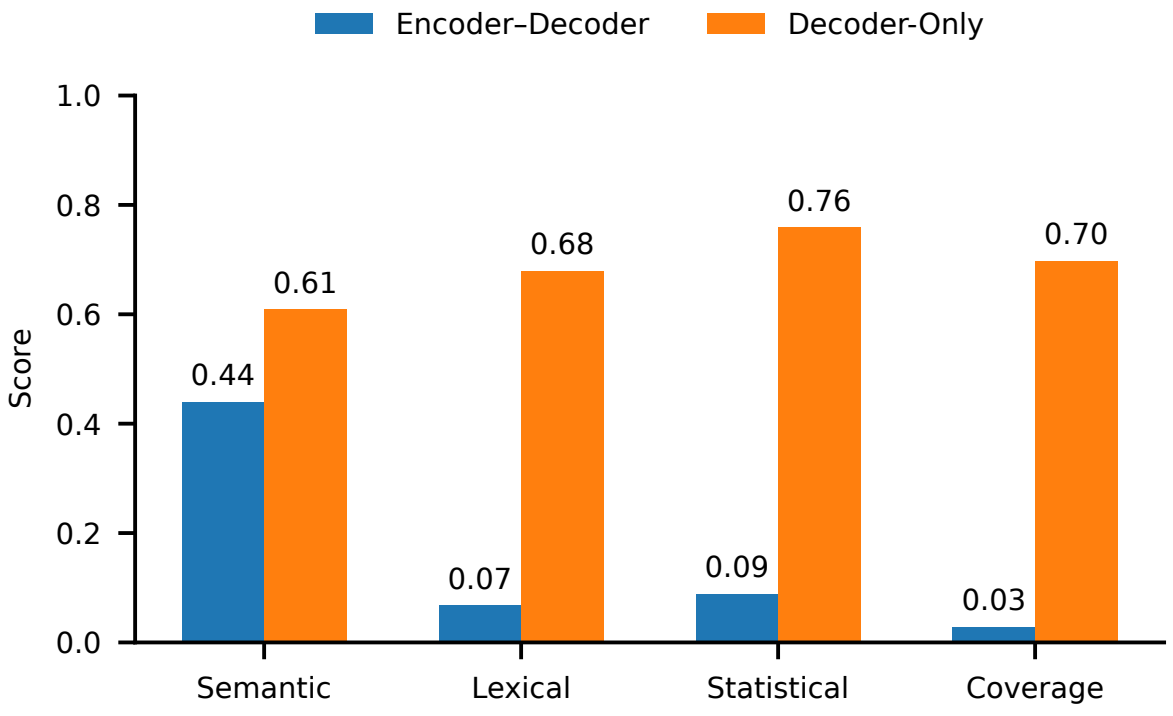

(a) Long responses

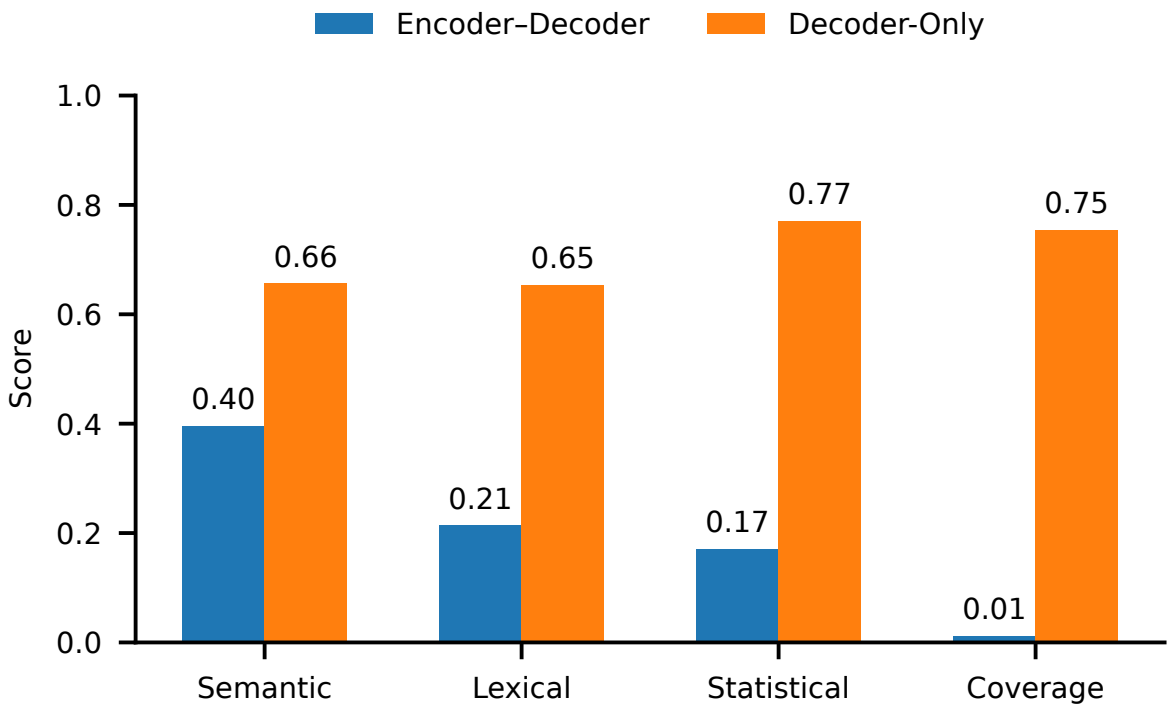

(b) Short responses

**Figure 4:** Architectural effects: comparison of decoder-only and encoder–decoder models based on mean normalized group scores.

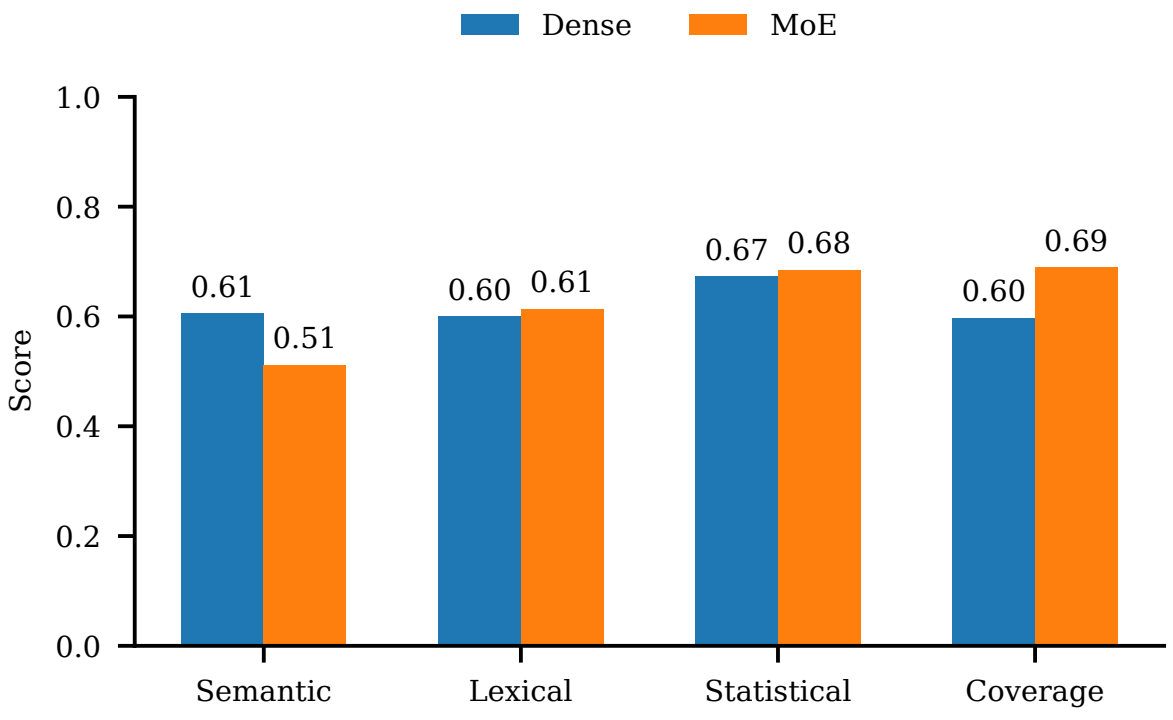

(a) Long responses

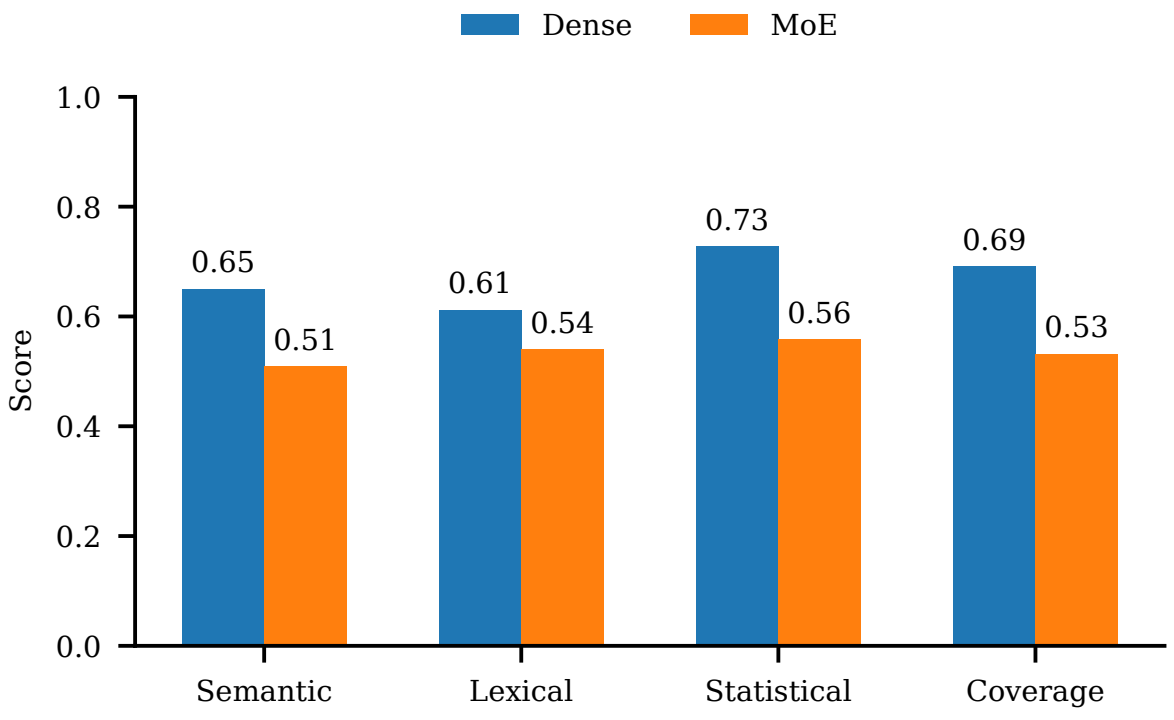

(b) Short responses

**Figure 5:** Design effects: comparison of dense and mixture-of-experts (MoE) architectures based on mean normalized group scores.

dimension is prioritized.

Finally, for Gemini-2, GPT-3.5, GPT-4.1, and Mistral Small, parameter efficiency is not reported due to unavailable or undisclosed parameter counts (or active-parameter estimates), preventing fair normalization. It should be noted that for MoE architectures, the total parameter count does not correspond to the number of parameters used during each inference step. Because routing mechanisms activate only a subset of experts per token, normalization by total parameters may bias efficiency estimates downward relative to dense models. Future work should incorporate active-parameter or FLOP-based normalization for more precise efficiency comparisons.

# 7 Conclusion

With the rapid growth of healthcare data and the increasing reliance on automated information systems, there is a growing need for reliable question answering systems capable of providing accurate medication-related information to both patients and healthcare professionals. In safety-critical domains such as healthcare, incorrect or incomplete responses can have significant consequences, making rigorous and comprehensive evaluation of large language models essential. In this work, we introduced MedicineQuAD, a benchmark dataset designed to systematically evaluate the performance of large language models in open-ended medication-related question answering.

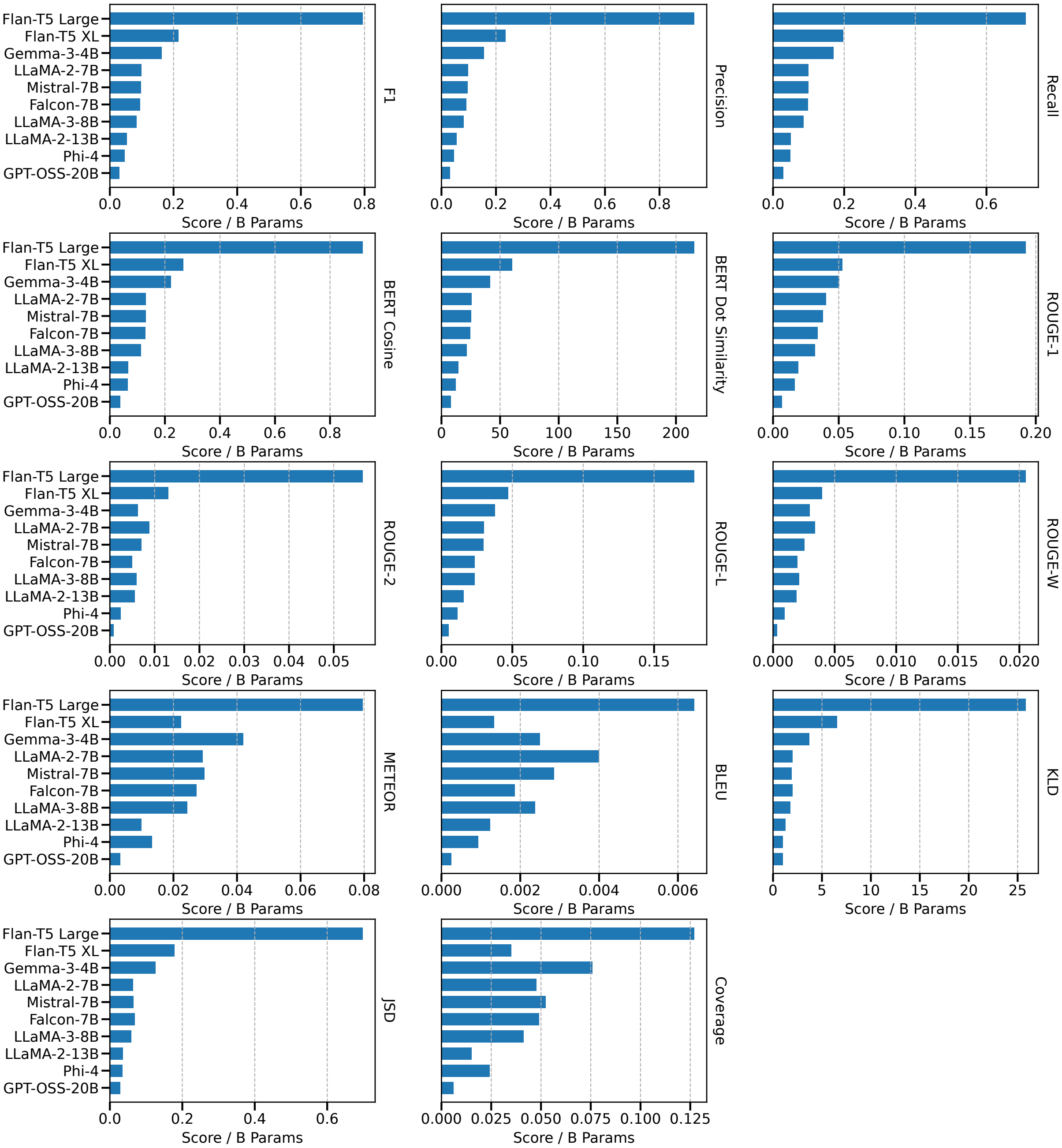

**Figure 6:** Parameter efficiency across metrics for short answers (metric score per billion parameters). For KLD and JSD, lower values indicate better performance, so smaller bars are better for these two metrics.

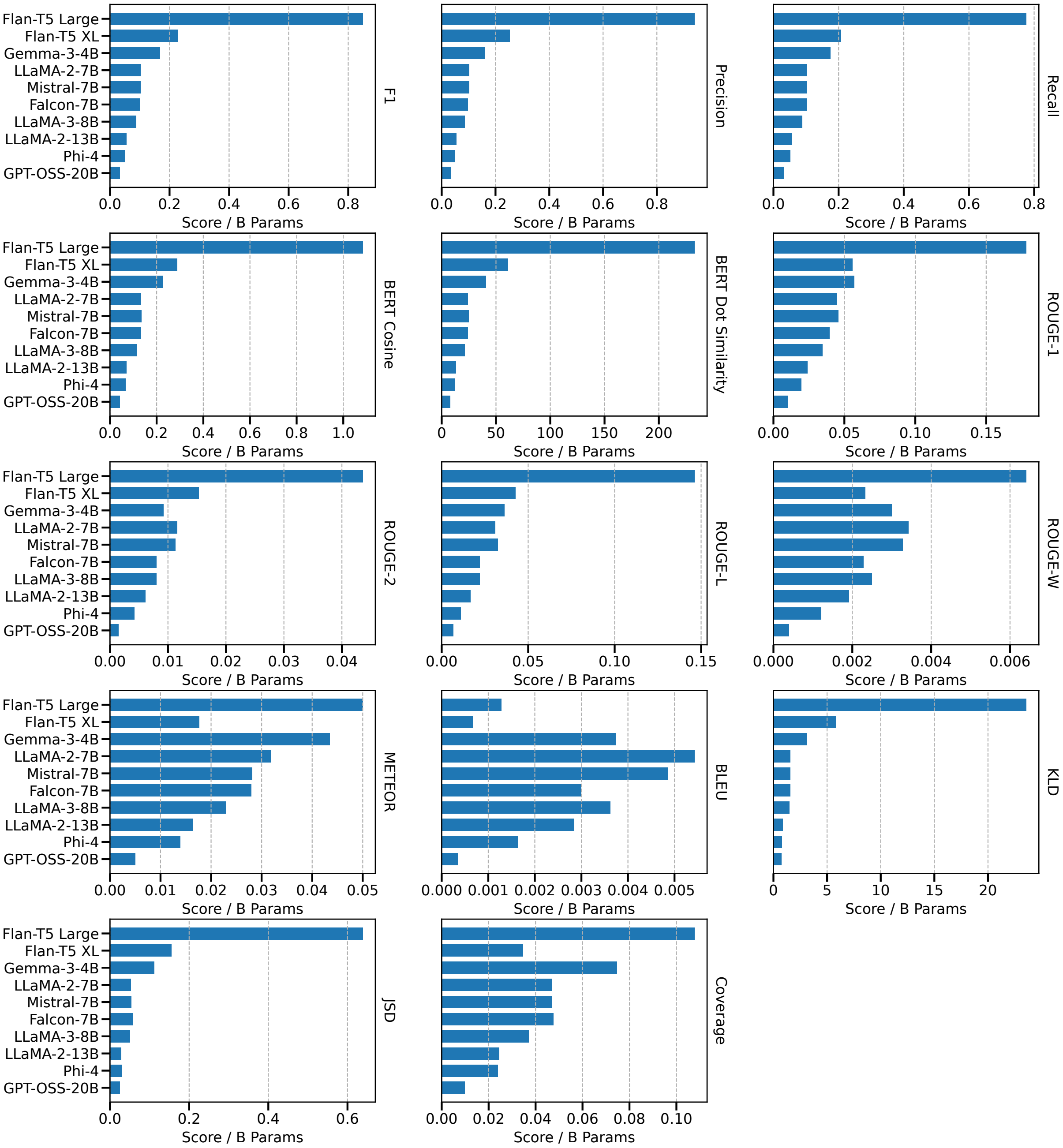

**Figure 7:** Parameter efficiency across metrics for long answers (metric score per billion parameters). For KLD and JSD, lower values indicate better performance, so smaller bars are better for these two metrics.

MedicineQuAD consists of 17,592 expert-written question–answer pairs derived from Consumer Medicine Information documents provided by the Australian Therapeutic Goods Administration, covering 1,466 medications and six standardized patient-centered questions per medication. Unlike many existing medical QA benchmarks that rely on exam-style or synthetic questions, MedicineQuAD is grounded in real-world regulatory medical documentation, providing a practical and clinically relevant evaluation setting. Using this dataset, we evaluated 16 widely used large language models representing diverse architectures, parameter scales, and deployment modalities. Model outputs were assessed using 14 complementary evaluation metrics spanning semantic similarity, lexical quality, statistical distribution alignment, and medical term coverage.

The results demonstrate that semantic similarity metrics alone are insufficient for evaluating medical QA systems. While several models achieve strong embedding-based semantic scores, their performance may differ substantially in other dimensions such as lexical precision, statistical fidelity, and information coverage. In particular, coverage and lexical alignment emerge as key differentiating factors, revealing cases where semantically plausible responses still omit medically important information. Our analysis also shows that architectural differences have a stronger influence on model behavior than design strategies such as dense versus mixture-of-experts architectures, with decoder-only models consistently outperforming encoder–decoder models across most evaluation dimensions.

Additionally, model performance varies between short and long response settings, indicating sensitivity to response length and content generation constraints. In particular, while mixture-of-experts architectures show modest advantages in coverage and statistical alignment for longer responses, dense models demonstrate more consistent and stronger performance across all evaluation dimensions in shorter responses.

Despite providing a comprehensive evaluation framework, several limitations should be acknowledged. The experiments were conducted in a standardized zero-shot setting without fine-tuning or retrieval augmentation, which may not fully reflect the capabilities of models in optimized deployment scenarios. Furthermore, the evaluation relies solely on automated metrics, and the inclusion of human expert assessment would provide valuable insight into clinical correctness and usability. Finally, MedicineQuAD is derived from Australian regulatory documentation, which may limit generalization to other healthcare systems and regulatory contexts.

## Declarations

**Funding:** To be included at the time of publication.

**Competing Interests:** The authors declare that they have no relevant financial or non-financial interests to disclose.

**Ethics approval and consent to participate:** Not applicable.

**Consent for publication:** All authors have read and approved the final manuscript and consent to its publication.

**Data availability Statement:** The data used in this study were derived from publicly available sources provided by the Therapeutic Goods Administration (TGA), Australia. The compiled dataset (MedicineQuAD) is based on publicly accessible medication information; however, it cannot be redistributed due to TGA usage policies. The original data can be accessed directly from the TGA website (https://www.tga.gov.au). Details of the data collection and processing methodology are provided in the manuscript to support reproducibility.

**Materials availability:** Not applicable.
**Code availability:** The code used in this study is available from the corresponding author upon request. Requests will be considered for academic and research purposes.
**Author contributions:** All authors contributed to the conception and design of the study. The manuscript was written collaboratively, and all authors reviewed and approved the final manuscript.

# Acknowledgments

To be included at the time of publication.

# Appendix

# A Model Response Samples

**Table 7:** Question and Ground Truth Responses for ABACAVIR/LAMIVUDINE VIATRIS

| **Field** | **Content** |
| --- | --- |
| Question | Why am I using ABACAVIR/LAMIVUDINE VIATRIS? |
| Short Ground Truth | ABACAVIR/LAMIVUDINE VIATRIS contains the active ingredients abacavir and lamivudine. ABACAVIR/LAMIVUDINE VIATRIS is used together with other antiretrovirals to slow down the progression of human immunodeficiency virus (HIV) infection, which can lead to Acquired Immune Deficiency Syndrome (AIDS) and other related illnesses (e.g. AIDS-related Complex or ARC). For more information, see Section 1. Why am I using ABACAVIR/LAMIVUDINE VIATRIS? in the full CMI. |
| Long Ground Truth | ABACAVIR/LAMIVUDINE VIATRIS contains the active ingredients abacavir and lamivudine. ABACAVIR/LAMIVUDINE VIATRIS belongs to a group of medicines called antiretrovirals. These are also available as separate medicinal products. ABACAVIR/LAMIVUDINE VIATRIS is used to treat human immunodeficiency virus (HIV) infection. The tablets do not cure AIDS or kill the HIV virus, but delay further damage to the immune system by stopping production of new viruses. You can still pass on HIV when taking this medicine, although the risk is lowered by effective antiretroviral therapy. You should still use proper precautions to prevent transmission. Discuss with your doctor the precautions needed to avoid infecting other people. ABACAVIR/LAMIVUDINE VIATRIS tablets are used together with other antiretrovirals to slow down the progression of HIV infection. |

**Table 8:** Model Responses for Short Evaluations

| | |
| --- | --- |
| **Falcon-7B** | Abacavir (brand name ABCV or Ziagen) is an antiretroviral medication used in the treatment of HIV (human immunodeficiency virus) infection, which causes AIDS. It is typically prescribed as part of combination therapy, known as antiretroviral therapy (ART), which includes at least two other drugs. The combination of these drugs helps to achieve a more effective suppression of HIV replication, improving the health of the patient and reducing the risk of transmitting the virus to others. |
| **GPT-3-5-Turbo** | ABACAVIR is a medication used to treat HIV infection. It belongs to a class of medications called nucleoside reverse transcriptase inhibitors (NRTIs). ABACAVIR works by interfering |
| | with the replication of HIV in the body, helping to reduce the viral load and improve the immune system. It is often used in combination with other antiretroviral medications to effectively manage HIV infection. It's important to take ABACAVIR exactly as prescribed by your healthcare provider to get the best results and minimize the risk of developing drug resistance. |
| **GPT-4-1** | **Abacavir** is a prescription medication used to treat **HIV (Human Immunodeficiency Virus) infection**. It belongs to a class of drugs called **nucleoside reverse transcriptase inhibitors (NRTIs)**. **Why are you using abacavir?** - **To control HIV infection:** Abacavir works by blocking an enzyme (reverse transcriptase) that HIV needs to multiply, which helps lower the amount of virus in your body. - **To improve immune function:** By reducing HIV levels, abacavir helps your immune system work better. - **To |
| **GPT-OSS-20B** | Abacavir (brand name **Ziagen®**) is a prescription medication that belongs to a class of antiretroviral drugs called **nucleoside reverse-transcriptase inhibitors (NRTIs)**. It's most commonly used as part of a combination therapy to treat people living with HIV/AIDS. Below is a general overview of why a clinician might prescribe abacavir and what you should know about it.<br>—<br>## 1. Why Use Abac |
| **Gemini_2** | ABACAVIR is an antiviral medication used to treat Human Immunodeficiency Virus (HIV) infection. It belongs to a class of drugs called nucleoside reverse transcriptase inhibitors (NRTIs).<br>Here's a breakdown of why you might be taking it:<br>* **HIV Treatment:** Abacavir helps to control HIV infection by preventing the virus from multiplying in your body. This can help to: * **Reduce the amount of HIV in your blood (viral load).** * **Increase the number of CD4 cells (a type of immune cell) |
| **Gemma-3-4B** | Okay, let's break down why you might be using Abacavir. It's a crucial medication for treating HIV, and understanding its role is important.<br>**What is Abacavir?**<br>Abacavir (brand names Ziagen, Karziram) is an antiretroviral drug used to treat HIV infection. It belongs to a class of drugs called nucleoside reverse transcriptase inhibitors (NRTIs).<br>**Why You Might Be Using It:**<br>Here's the most common reasons you'd be prescribed Abacavir:<br>1. **Part of an HIV Treatment Regimen (ART):** Abacavir is *almost always* used as part of a combination antiretroviral therapy (ART) regimen. This means it's taken alongside other medications to effectively control the virus and prevent its spread. It's rarely prescribed on its own.<br>2. **Specific HIV Strain:** Abacavir is particularly effective against certain strains |
| **Llama-2-13B** | You are using ABACAVIR to treat HIV infection. |
| **Llama-2-7B** | ABACAVIR is an antiretroviral medication used to treat HIV infection. It works by blocking the virus from multiplying, which can help slow down the progression of the disease. It is typically used in combination with other medications to form a complete treatment regimen. |
| **Llama-3-8B** | Abacavir is an antiretroviral medication used to treat HIV-1 infection. It belongs to a class of medications known as nucleoside reverse transcriptase inhibitors (NRTIs).<br>Abacavir works by:<br>1. Inhibiting the replication of HIV-1: The medication blocks the action of a specific enzyme, called reverse transcriptase, which is essential for the virus to replicate. 2. Reducing the viral load: By inhibiting viral replication, abacavir helps to reduce the amount of HIV-1 in the blood, thereby slowing down the progression of the disease.<br>Abacavir is often used in combination with other antiretroviral medications, such as lamivudine and zidovudine, to achieve better treatment outcomes.<br>When used as part of an antiretroviral therapy (ART) regimen, abacavir can help: |
| | 1. Slow down the progression of HIV-1 infection 2. Reduce the risk of HIV-related |
| **Mistral-7B** | Abacavir is a medication used to treat and prevent HIV (Human Immunodeficiency Virus), which causes AIDS (Acquired Immunodeficiency Syndrome). This drug is generally prescribed in combination with other antiretroviral medications to inhibit the replication of HIV in the body. It belongs to a class of antiretroviral drugs called nucleoside reverse transcriptase inhibitors (NRTIs). If you have been prescribed Abacavir, it means that your healthcare provider has determined that it is the best treatment option for your specific situation. Always remember to take Abacavir exactly as prescribed by your doctor and consult them if you have any concerns or questions. |
| **Mistral-8X7B** | Abacavir is an antiretroviral medication used to treat HIV infection. It belongs to a class of drugs known as nucleoside reverse transcriptase inhibitors (NRTIs). Abacavir is typically used in combination with other antiretroviral drugs to help control HIV infection, reduce the amount of HIV in the body, and increase CD4+ (T) cell counts. It is not a cure for HIV, but it can improve the quality of life and reduce the risk of complications from HIV disease. |
| **Mistral-Small** | Abacavir is an antiretroviral medication used to treat HIV (Human Immunodeficiency Virus) infection. It is typically used in combination with other HIV medications to help control the virus and slow the progression of the disease. Here are some reasons why you might be using abacavir:<br>1. **HIV Treatment**: Abacavir is primarily used to treat HIV infection.<br>2. **Prevention of HIV Transmission**: In some cases, abacavir may be used as part of a regimen to prevent the transmission of HIV from a pregnant person to their baby.<br>3. **Combination Therapy**: Abacavir is often used in combination with other antiretroviral drugs to create a highly active antiretroviral therapy (HAART) regimen. |
| **Phi_4** | Abacavir is an antiretroviral medication used primarily in the treatment of Human Immunodeficiency Virus (HIV) infection and acquired immunodeficiency syndrome (AIDS). It belongs to a class of drugs known as nucleoside reverse transcriptase inhibitors (NRTIs), which work by interfering with the action of reverse transcriptase, an enzyme HIV needs to replicate.<br>Here are some key points about using abacavir:<br>1. **Treatment of HIV/AIDS:** Abacavir effectively controls HIV infection, suppresses the viral load, and helps maintain the immune system. 2. **Combination Therapy:** It is usually combination with other HIV medications to prevent the virus from becoming resistant. 3. **Benefits:** Abacavir can help extend the life of individuals with HIV/AIDS, improve |
| **flan_t5_l** | ABACAVIR is a bacteriological test for the detection of bacterial species. |
| **flan_t5_xl** | ABACAVIR is a recombinant protein that is used to treat a variety of cancers. |

**Table 9:** Model Responses for Long Evaluations

| | |
|---|---|
| **GPT-3-5-Turbo** | ABACAVIR is a medication used to treat HIV infection. It belongs to a class of drugs called nucleoside reverse transcriptase inhibitors (NRTIs). ABACAVIR works by slowing down the progression of the HIV virus in the body. It is usually used in combination with other antiretroviral medications to help control the virus and improve the immune system. It is important to take ABACAVIR exactly as prescribed by your healthcare provider to get the most benefit from the medication. |
| **Falcon-7B** | Abacavir is primarily used in the treatment of HIV (human immunodeficiency virus) infection, which causes AIDS (acquired immune deficiency syndrome). It's part of antiretroviral therapy (ART) and works by inhibiting a specific enzyme called HIV reverse transcriptase, which is necessary for the virus to replicate. This helps prevent the virus from multiplying within your body, thereby slowing down disease progression and helping to preserve your immune system. |
| | Abacavir is often combined with other anti-HIV drugs in what's known as a three or four drug combination regimen, referred to as a "triple therapy" or "quadruple therapy." The choice of drugs depends on factors such as the specific characteristics of the HIV strain, your individual health status, and previous treatment history.<br>Abacavir comes in tablet form and is usually taken once daily. However, like all medications, it's important to take abacavir exactly as prescribed by your healthcare provider.<br>A significant concern with Abacavir is its association with a rare but serious allergic reaction called hypersensitivity syndrome. Symptoms can include fever, rash, nausea, and diarrhea, and in severe cases may lead to multi-organ failure or death. Because of this, many patients are tested for HLA-B*5701 before starting abacavir therapy. If this gene is present, the risk of developing a serious allergy to the medication is significantly higher, and doctors often choose to avoid abacavir in these cases.<br>If you have been prescribed abacavir, it's crucial to follow the instructions carefully and to report any unusual symptoms to your healthcare provider immediately, especially if you suspect an allergic reaction. |
| **gemma-3-12b** | Okay, let's discuss why you might be using Abacavir.<br>**What is Abacavir?**Abacavir (often sold under the brand name Ziagen) is an antiviral medication. It's a *nucleoside reverse transcriptase inhibitor (NRTI)*. That's a mouthful, so let's break it down: **Antiviral:** It fights against viruses.<br>**Why is it Used? (The Primary Reason): The *overwhelmingly* common reason someone is prescribed Abacavir is to treat **Human Immunodeficiency Virus (HIV) infection.** It's a key component of many HIV treatment regimens (often called antiretroviral therapy or ART). Abacavir is almost always used *in combination* with other HIV medications. It's rarely, if ever, used alone. The combination helps to suppress the virus, protect your immune system, and prevent the virus from developing resistance. * **Prevention of HIV Transmission:** In some cases, Abacavir may be prescribed as pre-exposure prophylaxis (PrEP) for individuals at high risk of HIV infection. This is to *prevent* infection, not treat it.<br>**How Does it Work in the Body (Simplified)?**<br>1. **HIV's Replication Process:** HIV uses an enzyme called reverse transcriptase to convert its RNA into DNA, which then gets integrated into your own cells. 2. **Abacavir's Interference:** Abacavir mimics a building block that HIV needs to make new DNA. When HIV tries to use Abacavir, it messes up the process, stopping the virus from replicating.<br>**Important Considerations & Potential Side Effects**<br>* **Genetic Testing is *Crucial*:** **This is the most important thing to know.** A significant percentage of people have a specific variation in a gene called *HLA-B*5701. Individuals with this variation are at high risk of a severe and potentially life-threatening allergic reaction to Abacavir. **Therefore, *everyone* being considered for Abacavir therapy *must* undergo HLA-B*5701 genetic testing *before* starting the medication.** If you test positive for this gene, Abacavir should *not* be used. * **Hypersensitivity Reaction:** Even without the *HLA-B*5701 variant, some people can experience a hypersensitivity reaction (allergic reaction) to Abacavir. This usually occurs within the first 6 weeks of starting the medication. Symptoms can include: * Rash * Fever * Mouth sores * Shortness of breath * Fatigue * Muscle aches * Nausea * **If you experience any of these symptoms, stop Abacavir and seek immediate medical attention.** * **Other Potential Side Effects:** Like all medications |
| **GPT-4-1** | **Abacavir** is a medication used to treat **HIV infection** (Human Immunodeficiency Virus). It belongs to a class of drugs called **nucleoside reverse transcriptase inhibitors (NRTIs)**.<br>**Reasons you may be using abacavir:** - **To control HIV infection**: Abacavir helps to lower the amount of HIV in your body (viral load) and increase the number of immune cells (CD4 cells). - **To prevent HIV complications**: By controlling the virus, abacavir helps reduce the risk of HIV-related illnesses and improves immune function. - **To decrease transmission**: Successful HIV treatment with abacavir (as part of combination antiretroviral therapy) lowers the chance of spreading HIV to others. |
| | **Important notes:** - Abacavir is **not a cure for HIV**, but it helps manage the infection. - It is usually prescribed **in combination with other antiretroviral medications**. - Before starting abacavir, you may need a genetic test (HLA-B*5701) to check for hypersensitivity risk. - Do not stop taking abacavir without consulting your healthcare provider.<br>If you have more specific questions about your prescription, let me know! |
| **Llama-2-7B** | ABACAVIR is an antiretroviral medication that is used to treat HIV (Human Immunodeficiency Virus). It works by stopping the virus from multiplying and infecting new cells in the body. ABACAVIR is usually used in combination with other medications to treat HIV infection.<br>ABACAVIR is used to treat HIV infection in adults and children who are at least 3 months old. It is also used to prevent HIV infection in people who are at high risk of getting HIV infection.<br>Common side effects of ABACAVIR include:<br>* Nausea * Diarrhea * Fatigue * Headache * Muscle pain * Abdominal pain<br>Less common side effects of ABACAVIR include:<br>* Rash * Itching * Joint pain * Changes in liver function tests * Changes in kidney function tests<br>ABACAVIR can also cause a rare but serious side effect called lactic acidosis. This is a buildup of lactic acid in the blood that can cause serious health problems. If you experience any of the following symptoms, you should seek medical attention right away:<br>* Shortness of breath * Fatigue * Muscle weakness * Pain in the upper stomach (abdomen) * Nausea and vomiting<br>It is important to take ABACAVIR exactly as directed by your healthcare provider. Do not stop taking ABACAVIR without consulting your healthcare provider, as this can lead to a return of HIV symptoms.<br>It is also important to know that ABACAVIR can interact with certain foods, such as grapefruit juice, and certain medications, such as rifampin. You should inform your healthcare provider of all medications you are taking, including over-the-counter medications and supplements.<br>In summary, ABACAVIR is an antiretroviral medication used to treat HIV infection. It works by stopping the virus from multiplying and infecting new cells in the body. Common side effects include nausea, diarrhea, fatigue, and headache. Less common side effects include rash, itching, joint pain, and changes in liver or kidney function tests. ABACAVIR can also cause lactic acidosis, a rare but serious side effect. It is important to take ABACAVIR exactly as directed and to inform your healthcare provider of all medications you are taking. |
| **Mistral-7B** | Abacavir is an antiretroviral medication used to treat HIV (Human Immunodeficiency Virus) infection. It works by inhibiting the reverse transcriptase enzyme, which is essential for the HIV virus to replicate. By inhibiting this enzyme, abacavir helps to reduce the amount of HIV in your body, thereby slowing down the progression of the disease and improving your immune system.<br>Abacavir is often used in combination with other antiretroviral drugs as part of highly active antiretroviral therapy (HAART). It's important to note that while abacavir doesn't cure HIV, it can significantly improve the quality of life for people living with HIV and help them live longer, healthier lives.<br>If you have specific questions about your medication or are experiencing any side effects, it's always best to consult with your healthcare provider. They can provide you with personalized advice based on your medical history and current health status. |
| **GPT-OSS-20B** | **Why abacavir (brand name *Reyataz* and others) is prescribed**<br><br>Abacavir is a *nucleoside reverse transcriptase inhibitor* (NRTI), one of the core drugs used to treat human immunodeficiency virus (HIV) infection. Here's why it's part of your regimen:<br>\| Why abacavir is used \| Why it matters \| \|———————-\|—————-\| \| **Blocks HIV replication** \| Abacavir gets incorporated into the viral DNA chain during reverse transcription. Once incorporated, it prevents the addition of further nucleotides, effectively stopping the virus from copying itself. \| \| **Used in combination therapy** \| HIV is highly adaptable. |
| | By pairing abacavir with other antiretroviral drugs from different classes (e.g., integrase inhibitors, protease |
| **Mistral-8X7B** | Abacavir is an antiretroviral medication used to treat and prevent HIV/AIDS. It works by blocking the action of a reverse transcriptase enzyme, which is needed for the HIV virus to multiply. By blocking this enzyme, abacavir helps reduce the amount of HIV in the body, which in turn helps slow down the progression of the disease and improve the immune system's function. It is important to note that abacavir can cause a serious allergic reaction in some people, so it is usually only prescribed to individuals who have tested negative for a specific genetic marker (HLA-B*5701) that indicates an increased risk of this reaction. As always, it is important to take any medication exactly as prescribed by your healthcare provider, and to discuss any questions or concerns you may have about your medication with them. |
| **Llama-2-13B** | ABACAVIR is an antiretroviral medication that is used to treat HIV infection. It belongs to a class of drugs called nucleoside reverse transcriptase inhibitors (NRTIs), which work by blocking the ability of the virus to replicate itself.<br>ABACAVIR is typically used in combination with other antiretroviral medications to treat HIV infection. It is important to follow the dosage instructions provided by your healthcare provider and to take the medication as directed.<br>Common side effects of ABACAVIR include nausea, vomiting, diarrhea, and headache. In rare cases, more serious side effects such as allergic reactions or liver damage may occur. It is important to seek medical attention if you experience any unusual symptoms while taking ABACAVIR.<br>It is important to note that ABACAVIR is not a cure for HIV, and it is not a prevention method for HIV. It is only one part of a comprehensive treatment plan that includes other medications and lifestyle changes. It is important to follow your healthcare provider's instructions carefully and to take the medication as directed to ensure that it is effective in treating your HIV infection. |
| **Gemini_2** | Okay, let's talk about why you might be using abacavir.<br>**Abacavir is an antiretroviral medication, specifically a nucleoside reverse transcriptase inhibitor (NRTI). It's primarily used to treat HIV (Human Immunodeficiency Virus) infection.**<br>Here's a breakdown of why it's used and what it does:<br>**1. Treatment of HIV:**HIV Replication:** HIV is a virus that attacks the immune system. It replicates by inserting its genetic material into human cells. **How Abacavir Works:** Abacavir works by interfering with a crucial enzyme called reverse transcriptase. This enzyme is essential for HIV to copy its genetic material. By blocking reverse transcriptase, abacavir prevents the virus from replicating and spreading. **Part of Combination Therapy:** Abacavir is almost always used in combination with other antiretroviral medications. This is because using multiple drugs that target different parts of the HIV lifecycle is more effective at controlling the virus and preventing drug resistance.<br>**2. Important Considerations:**Not a Cure:** It's important to understand that abacavir, like other antiretrovirals, is not a cure for HIV. It helps to control the virus, reduce the viral load , and improve the health of the immune system. * **Lifelong Treatment:** People with HIV typically need to take antiretroviral medications, including abacavir, for the rest of their lives to keep the virus under control. **Side Effects:** Like all medications, abacavir can cause side effects. These can include nausea, vomiting, diarrhea, headache, fatigue, and skin rash. It's important to discuss any side effects with your doctor. **Important Note:**I am an AI and cannot provide medical advice.** The information I've provided is for general knowledge and informational purposes only, and does not constitute medical advice. |
| **Llama-3-8B** | Abacavir is an antiretroviral medication used to treat HIV/AIDS. It belongs to a class of medications called nucleoside reverse transcriptase inhibitors (NRTIs).<br>Abacavir works by inhibiting the activity of the reverse transcriptase enzyme, which is necessary for the replication of HIV. By blocking this enzyme, abacavir prevents the virus from multiplying and reduces the amount of HIV in the blood. |
| | Abacavir is often used in combination with other medications, such as lamivudine and zidovudine, to treat HIV/AIDS. It is typically prescribed in a fixed-dose combination product, such as Trizivir (abacavir, lamivudine, and zidovudine).<br>Common reasons for using abacavir include:<br>1. To reduce the viral load in people with HIV/AIDS. 2. To prevent the progression of HIV to AIDS. 3. To reduce the risk of transmitting HIV to others. 4. To treat HIV-related symptoms and complications, such as anemia, thrombocytopenia, and HIV-related dementia.<br>It's essential to follow your doctor's instructions and take abacavir exactly as prescribed. This medication is usually taken twice a day, with or without food. However, your doctor may adjust your dosage or recommend a different medication schedule based on your individual needs. |
| **Phi_4** | Abacavir is an antiretroviral medication commonly used to treat HIV (human immunodeficiency virus) infection. It belongs to a class of drugs known as nucleoside reverse transcriptase inhibitors (NRTIs). Here's a brief overview of its uses and how it works:<br>### Uses: 1. **Treatment of HIV:** Abacavir is usually prescribed as part of a combination therapy for people with HIV. It is not used alone but is combined with other antiretroviral medications to help control the virus. 2. **Reducing Viral Load:** By suppressing the replication of HIV, abacavir helps reduce the viral load in your body, which can improve immune function and decrease the risk of HIV-related illnesses. 3. **Preventing HIV Progression:** With effective treatment, abacavir can help prevent the progression from HIV to AIDS (acquired immunodeficiency syndrome). ### Mechanism of Action: Abacavir is converted into its active form, carbovir triphosphate, within the body. It works by inhibiting reverse transcriptase, an enzyme that the HIV virus uses to convert its RNA into DNA. This process is crucial for the virus to replicate and spread. also By blocking reverse transcriptase, abacavir helps to reduce the amount of HIV in the body, and controlling the infection. ### Considerations: - **Genetic Testing:** Before starting abacavir, it is essential to undergo genetic testing for the HLA-B*5701 allele. People with this genetic marker have a significantly increased risk of developing a serious allergic reaction to abacavir. - **Side Effects:** Common side effects can include nausea, vomiting, fatigue, and diarrhea. However, serious hypersensitivity reactions have been reported, which make genetic testing crucial before initiating therapy. Always follow your healthcare provider's instructions regarding the use of abacavir, and promptly report any unusual symptoms or side effects. |
| **flan_t5_l** | ABACAVIR is used to treat a rare form of cancer called glioblastoma. |
| **flan_t5_xl** | I am using ABACAVIR to treat a viral infection in my body. It is used to treat acute bacterial endocarditis (ABE). |
| **Gemma-3-4B** | Okay, let's break down why you might be using Abacavir (ABV) and what it's for.<br>**What is Abacavir?** Abacavir is an antiretroviral medication used to treat HIV infection. It belongs to a class of drugs called nucleoside reverse transcriptase inhibitors (NRTIs).<br>**Why are you likely using it? **As Part of an HIV Treatment Regimen:** Abacavir is almost *always* used in combination with other antiretroviral medications. It's rarely taken alone. The typical regimens include:* **First-Line Therapy:** Often combined with drugs like AZT, 3TC, or TDF and a boosting agent like ritonavir or dolutegravir. * **Later in Treatment can be added to existing regimens when newer aren't suitable for a patient's individual circumstances. **How does Abacavir work?** 1. **HIV Replication:** HIV attacks healthy cells and uses their machinery to make copies of itself. 2. **Reverse Transcriptase:** A key enzyme called reverse transcriptase converts the virus's RNA into DNA, which then integrates into the host cell's DNA. 3. **Abacavir's Action:** Abacavir blocks the action of reverse transcriptase, preventing the virus from replicating.**Important Considerations & Potential Side Effects:** **HLA-B*5701 Test:** *Crucially*, before starting Abacavir, you *must* undergo a test for the HLA-B*5701 gene. This gene is highly associated with a severe and potentially life-threatening side effect called hypersensitivity reactions (allergic reactions). If you have this gene, you should *not* take Abacavir. |